\documentclass[a4paper,fleqn]{cas-sc}

\usepackage[authoryear]{natbib}

\usepackage{amsmath,amsfonts,bm}

\def\eqref#1{equation~\ref{#1}}

\def\1{\bm{1}}

\DeclareMathAlphabet{\mathsfit}{\encodingdefault}{\sfdefault}{m}{sl}
\SetMathAlphabet{\mathsfit}{bold}{\encodingdefault}{\sfdefault}{bx}{n}

\usepackage{amsthm}
\usepackage{alphalph}
\usepackage{placeins}
\usepackage{url}

\newtheorem{definition}{Definition}
\newtheorem{proposition}{Proposition}

\begin{document}
\let\WriteBookmarks\relax
\def\floatpagepagefraction{1}
\def\textpagefraction{.001}

\shorttitle{Frame-Count Bias in Frame-Level Explanations of Video Models}
\shortauthors{L.N. Wijayasingha}

\title[mode=title]{Frame-Count Bias in Frame-Level Explanations of Video Models}

\author[1]{Lahiru Nuwan Wijayasingha}[orcid=0009-0005-1889-3374]
\cormark[1]
\ead{xlahirunuwan@gmail.com}
\credit{Conceptualization, Methodology, Software, Formal analysis, Investigation, Validation, Visualization, Writing -- original draft, Writing -- review and editing}
\affiliation[1]{organization={Independent Researcher},
            city={Veyangoda},
            country={Sri Lanka}}

\cortext[1]{Corresponding author}

\begin{abstract}
Frame-level attribution methods explain a video classifier by giving each frame a score meant to show how much the prediction depends on that frame.
But a video often shows the same evidence in many frames, for example in a still shot.
Frame scores can then depend on how many frames show the evidence, not only on the model.
We call this frame-count bias.
Its common form is dilution: when evidence is shown in more frames, each frame's score falls, although the model depends on the evidence as much as before.
For Shapley values and other methods whose scores add up to a fixed total, some dilution follows from their definition.
We measure its size in practice, and whether other methods also dilute.
When we repeat frames on five video classifiers, all six attribution methods we test dilute in every case but one, and control clips show that the repetition causes this for most of them.
In natural videos on V-JEPA2, the more important of two parts is ranked lower in 42\% of comparisons when it is the longer part, but in only 25\% when both parts are equally long.
As a remedy, we score groups of similar frames, found automatically with DINOv2.
On four of the five models, this removes most of the dilution and needs fewer model evaluations; splitting the clip into equal blocks of frames does not.
On the fifth model, repeating evidence makes the model depend on it more, but group scores rise less than this dependence.
\end{abstract}


\maketitle

\section{Introduction}
\label{sec:intro}

A video classifier takes a clip of frames and predicts a class, such as ``opening a door''.
A frame-level attribution method explains this prediction by giving each frame a score.
The score is meant to answer one question: how much does the prediction depend on this frame?
We study six attribution methods of three kinds.
Shapley values~\citep{lloyd_s__shapley_005c222c, strumbeljerik_42cc2316}, including the Element Shapley Value of Play Fair~\citep{will_price_ec92d5a0}, share the model's output among the frames, by averaging how much each frame adds to different subsets of the other frames.
Leave-one-out and occlusion~\citep{matthew_d__zeiler_d7ae7e07} remove or cover one frame and measure how much the output changes.
Integrated Gradients~\citep{mukund_sundararajan_62086538} and Grad-CAM~\citep{ramprasaath_r__selvaraju_bb3d7670} use the model's gradients with respect to each frame.

\paragraph{The problem: the same evidence is shown in many frames.}
Neighbouring frames of a video often look almost the same.
A still shot, a slow movement or a fixed background shows the same evidence in many frames in a row.
For the model, such frames can stand in for each other: removing one of them changes the output very little, because the others still show the evidence.
An attribution method must still give each of these frames its own score.
Its scores therefore depend on two things: how much the model depends on the evidence, and in how many frames the evidence appears.
Only the first is a property of the model.
The second is a property of the video: its frame rate, how its frames were sampled, and how long the evidence stays on screen.
We call the dependence of the scores on the number of frames \emph{frame-count bias}.
A small example shows its most common form.
Suppose the prediction rests on one piece of evidence, and the clip shows it in one frame, which gets a Shapley value of 1.
Now suppose the camera holds the same view for four frames instead, and the model's output stays the same.
The four frames are interchangeable, so Shapley values split the credit equally, and each frame gets $1/4$.
The model depends on the evidence exactly as before, but each frame looks four times less important.
We call this \emph{dilution}.
Is splitting the credit wrong?
If a score answers how necessary one frame is when all the others are present, each of the four frames is indeed less necessary.
But frame scores are often used to compare parts of a video, to see which part the model relies on more; then a score must not depend on how many frames show the evidence, or a shot that the camera holds longer, or the same video at a higher frame rate, looks less important although the model's output is unchanged.
We study this use, so each of the four frames should keep the score 1 (Section~\ref{sec:problem}).
For Shapley values, the split follows from two of their defining properties: the scores add up to a fixed total, and interchangeable frames get equal scores (Propositions~\ref{prop:conflict} and~\ref{prop:split}).
These properties do not tell how large the effect is on real video models, whether attribution methods without a fixed total also dilute, or whether dilution changes which parts of a video look more important; we measure all three.
Leave-one-out, for example, has no fixed total, but fails in a different way: removing one of the four frames leaves the other three, so each frame looks almost unimportant.

\begin{figure}[pos=t]
\centering
\includegraphics[width=0.9\textwidth]{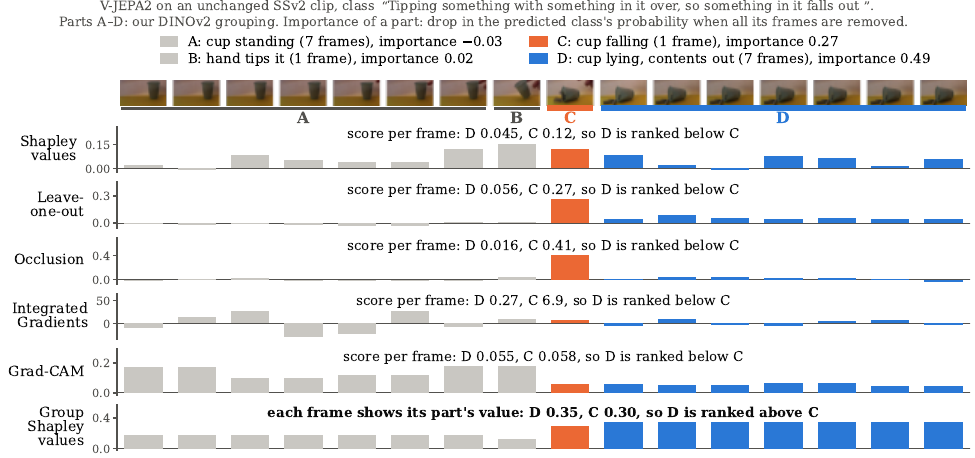}
\caption{Dilution makes evidence that is shown in many frames look less important. The model depends more on part D than on part C, yet all five frame-level attribution methods rank D below C; group Shapley values (Section~\ref{sec:groups}) rank D above C, as the model does. We chose this clip as a clear example; Sections~\ref{sec:natural} and~\ref{sec:groups} give the results over all videos.}
\label{fig:example}
\end{figure}

\paragraph{Why it matters, and why it is hard.}
Dilution misleads a user in two ways.
First, evidence shown in many frames gets small scores per frame, so it can be ranked below evidence shown in fewer frames, even when the model depends on it more (Figure~\ref{fig:example}).
Second, sampling the same video more densely lowers every frame's score, while the model depends on the evidence as before.
Both happen in natural videos.
On V-JEPA2, Shapley values rank the more important of two parts of a clip lower in 42\% of comparisons when it is at least twice as long as the other part, against 25\% when the two parts have equal length.
Sampling the most important quarter of a clip twice as densely lowers the Shapley value of each of its frames to 0.67 of its earlier value, while the model's dependence on that quarter stays at 0.96 of its earlier value (Section~\ref{sec:natural}).
The problem is hard for two reasons.
There is no ground truth for attributions, so the yardstick must come from the model itself; we use the drop in the model's output when all frames that show the evidence are removed together.
A frame's score cannot be corrected afterwards without knowing which frames show the same evidence, and for a new video this is not given.
Simply cutting the clip into fixed windows of frames does not work: a window can split one run of similar frames into several pieces, so its credit is divided again.

\paragraph{This work.}
As a remedy, we use group attribution: frames that show the same evidence form one group, the group receives one score, and every frame of the group displays that score.
Our contributions are the following.
(1)~We define frame-count bias by comparing a frame's score with the model's own change in dependence on the evidence.
As a direct consequence, attribution methods whose scores add up to a fixed total must dilute, by exactly the factor $m$ when the whole clip is sampled $m$ times as densely (Section~\ref{sec:problem}).
(2)~We repeat frames in a controlled way and compare with control clips.
Across six attribution methods and five video classifiers, every attribution method dilutes on every model, with one exception (Grad-CAM on V-JEPA2), and for most of them the repetition causes it (Section~\ref{sec:e1}).
(3)~In natural videos, the models almost never need any single frame, dilution changes which part of a clip looks more important, and sampling more densely with real, distinct frames also dilutes (Section~\ref{sec:natural}).
(4)~We prove that when a content is shown in more frames, all in one group, its group Shapley value stays the same, as long as the model's output does not depend on how many frames show the content (Proposition~\ref{prop:group}).
We find the groups with DINOv2 at a fixed average-linkage threshold, without being told which frames show the same evidence.
On four of the five models, a repeated frame then keeps 0.54--1.00 of the model's change, against 0.15--0.32 with frame-level Shapley values, while fixed windows do not remove the dilution (Section~\ref{sec:groups}).
Group values never divide credit, but on MC3-18 they rise less than the model's change when evidence is repeated; Section~\ref{sec:limitations} discusses this and the other limits of our evidence.

\section{Problem formulation}
\label{sec:problem}

\paragraph{Setting.}
Let $f$ be a video classifier and $x = (x_1, \dots, x_n)$ a clip of $n$ frames, with frame indices $N = \{1, \dots, n\}$.
Let $c$ be the class predicted for $x$, and $f_c(x)$ its probability; to measure how much the prediction depends on some frames, we remove them and see how this probability changes.
For a set of frames $S \subseteq N$, let $x_S$ be the clip in which the frames outside $S$ are removed; Section~\ref{sec:removal} describes the two ways in which we remove frames.
The \emph{value function} $v(S) = f_c(x_S)$ is the probability of class $c$ when only the frames in $S$ are kept.
When no frame is kept, we follow Play Fair~\citep{will_price_ec92d5a0} and set $v(\emptyset) = 1/K$ for $K$ classes ($K = 101$ on UCF101 and $174$ on SSv2).

\paragraph{Contents and importance.}
A \emph{content} is a set of frames $C \subseteq N$ that show the same evidence, such as a still shot or a pause in a movement; in our controlled experiments, it is one frame together with its copies.
The \emph{importance} of a set of frames $A \subseteq N$ is the drop in probability when all frames in $A$ are removed together:
\begin{equation}
  I(A) = v(N) - v(N \setminus A).
  \label{eq:importance}
\end{equation}
We call $I(C)$ the model's \emph{dependence} on the content $C$, and use it as our yardstick.
It comes from the model alone, and because it removes all frames of the content together, showing the content in more frames cannot by itself change it: $I(C)$ changes only if the model's output on the full clip, or on the clip without the content, changes.
Its limits, and a check with a yardstick that averages over subsets of the other frames, are in Appendices~\ref{app:importance} and~\ref{app:reference}.

\subsection{Dilution}
\label{sec:attr-requirements}

We compare a clip $x$, in which the content $C$ is shown in $|C|$ frames, with a clip $x'$, in which it is shown in $|C'| = m\,|C|$ frames, either as copies or because that part of the video is sampled more densely.
The model's change in dependence on the content is $r_I = I'(C') / I(C)$, where $I'$ is the importance computed on $x'$.
For an attribution method with scores $\phi_i$ on $x$ and $\phi'_i$ on $x'$ for the class $c$, let $\bar\phi_C$ and $\bar\phi'_{C'}$ be the mean score of one frame of the content; the attribution method's change is $r_\phi = \bar\phi'_{C'} / \bar\phi_C$.

\begin{definition}[Frame-count bias]
\label{def:dilution}
A frame-level attribution method shows \emph{frame-count bias} for the content $C$ when $r_\phi \ne r_I$.
It \emph{dilutes} $C$ when $r_\phi < r_I$, and it \emph{inflates} $C$ when $r_\phi > r_I$.
\end{definition}

We compare $r_\phi$ with $r_I$, not with 1, because the model itself may depend more or less on evidence that is shown more often.
A frame's score should change by the same factor as the model's dependence:
\begin{equation}
  r_\phi = r_I .
  \label{eq:requirement}
\end{equation}
For example, if the model depends on the content as before ($r_I = 1$), each frame of the content should keep its score ($r_\phi = 1$).
This requirement treats the score of a frame as the score of the evidence that the frame shows, which is how users read frame scores when they compare frames or parts of a video, and it means that frame scores should not be added up over a part of the video, because each frame of a content already carries the score of the whole content.

\paragraph{Attribution methods with a fixed total.}
We call an attribution method \emph{efficient} if its scores add up to the change in output between the full clip and the empty clip, $\sum_{i \in N} \phi_i = v(N) - v(\emptyset)$.
Shapley values and Play Fair are efficient, and Integrated Gradients has the same property for the logit.

\begin{proposition}[Efficient frame-level attribution methods dilute]
\label{prop:conflict}
Let a frame-level attribution method be efficient, and let $R = \sum_{i \in N \setminus C} \phi_i$ and $R' = \sum_{i \in N' \setminus C'} \phi'_i$ be the summed scores of the frames outside the content in $x$ and $x'$.
Then $r_\phi = r_I$ holds only if $v(N') - v(\emptyset) - R' = m\, r_I \bigl( v(N) - v(\emptyset) - R \bigr)$.
In particular, if the content is the whole clip ($C = N$), as when the same part of a video is sampled $m$ times as densely, then $r_\phi = r_I / m$: the attribution method dilutes by exactly the factor $m$.
\end{proposition}

The proof is in Appendix~\ref{app:conflict-proof}.
In words, the model's output fixes the total of the scores, and the frames of the content share what the other frames leave.
For each of them to keep up with the model, this share would have to grow $m$ times as fast as the model's dependence on the content, and nothing in an efficient attribution method makes it do so.
When the content is the whole clip, $m$ times as many frames share the same total, so the requirement $r_\phi = r_I$ holds only if $m = 1$ or $r_I = 0$.
On MC3-18, showing every frame two or three times indeed lowers every frame's score to about $1/m$ of its value for Shapley values, Integrated Gradients, Grad-CAM and occlusion, while the model's output barely changes (Appendix~\ref{app:whole-repeat}).
A group attribution avoids this, because a group counts as one player however many frames it spans (Section~\ref{sec:groups}).

\subsection{How each attribution method depends on the number of frames}
\label{sec:why}

We study six frame-level attribution methods, which compute a frame's score in three ways: by sharing a total, by removing one frame, or from gradients.
We do not test mask optimisation~\citep{ruth_c__fong_7e902699, zhenqiang_li_45594fd6} or linear surrogate models, and Appendix~\ref{app:methods} gives the full analysis of each attribution method.
\emph{Sharing a total.}
The Shapley value of frame $i$ averages how much the frame adds to the output over all sets $S$ of other frames, $\phi_i = \sum_{S \subseteq N \setminus \{i\}} \tfrac{|S|!\,(n - |S| - 1)!}{n!} \bigl[ v(S \cup \{i\}) - v(S) \bigr]$.
Shapley values are efficient, so Proposition~\ref{prop:conflict} applies.
They also give equal scores to frames that are \emph{interchangeable}, that is, $v(S \cup \{i\}) = v(S \cup \{j\})$ for every set $S$ of other frames, as for the frames of a perfectly still shot; Proposition~\ref{prop:split} below makes this exact and extends it to nearly interchangeable frames, such as those of a slow movement.
Play Fair's Element Shapley Values are the same quantity with removed frames taken out of the clip, and differ from ours only in how the average over subsets is estimated.
\emph{Removing one frame.}
Leave-one-out scores frame $i$ by $\phi_i = v(N) - v(N \setminus \{i\})$.
If a content has $m \ge 2$ frames, removing one of them leaves $m - 1$ frames that show it, so every frame of the content scores close to zero, even when its importance $I(C)$ is large.
Occlusion~\citep{matthew_d__zeiler_d7ae7e07} instead replaces the frame with a flat frame, in the average colour of the model's input normalisation.
The same argument applies to the part of its score that comes from losing the frame's content, but the score also contains the model's response to the flat frame, which can be as large as the importance itself (Appendix~\ref{app:flat-frame}).
\emph{Gradients.}
Integrated Gradients moves along a straight path from a clip of flat frames to the input clip, adds up the gradients of the class logit along the way, and multiplies them by how much each pixel changes; a frame's score is the sum over its pixels.
These scores add up to the change in the logit between the two clips, so Proposition~\ref{prop:conflict} applies on the logit scale; when the content is only part of the clip, this fixes only the total, and the model's gradients decide how it is split among the copies.
With 32 steps, the scores add up to the logit change within a few percent on R3D-50, R3D-18 and MC3-18; on V-JEPA2 they do not even with 256 steps, so there Integrated Gradients is not efficient in practice (Appendix~\ref{app:ig-steps}).
Grad-CAM weights the model's internal feature maps at each time step by the gradient of the class logit, averaged over the clip (Appendix~\ref{app:methods} gives the formula).
Its definition does not divide a score among frames, so a copy would get about the score of the original frame, but the model can still lower it: our models pool their features over time before the classifier, so the gradient at each time step, and with it every frame's score, shrinks as the number of time steps grows.
Directly before average pooling, and without its final ReLU, Grad-CAM equals class activation mapping~\citep{bolei_zhou_cam}, and then Proposition~\ref{prop:conflict} applies exactly.

\begin{proposition}[Interchangeable frames share the credit equally]
\label{prop:split}
Let $\varepsilon \ge 0$, and let $i, j \in N$ be two frames with
$|v(S \cup \{i\}) - v(S \cup \{j\})| \le \varepsilon$ for every $S \subseteq N \setminus \{i, j\}$.
Then $|\phi_i - \phi_j| \le \varepsilon$.
Consequently, if every pair of frames in a content $C$ of $m$ frames satisfies this condition, then every frame $i \in C$ satisfies
$|\phi_i - \Phi_C / m| \le (m - 1)\,\varepsilon / m$, where $\Phi_C = \sum_{j \in C} \phi_j$.
In particular, if the frames of $C$ are interchangeable ($\varepsilon = 0$), then $\phi_i = \Phi_C / m$ for every $i \in C$.
\end{proposition}

The proof is in Appendix~\ref{app:proofs}.
So each of $m$ interchangeable frames receives exactly $1/m$ of the content's summed value $\Phi_C$, and keeps its score only if $\Phi_C$ grows in proportion to $m$, which nothing requires.
In our experiments, $\Phi_C$ grows more slowly than $m$ on all five models: at the largest number of copies, one copy keeps 0.16--0.62 of its reference score (Table~\ref{tab:per-copy} in Appendix~\ref{app:per-copy}).
How frames are removed changes only the size of $\varepsilon$ (Section~\ref{sec:removal}), so the argument holds for any removal operator, and therefore also for Play Fair.

\section{How we test for frame-count bias}
\label{sec:setup}

\subsection{Experiments and the conditions they need}
\label{sec:requirements}

We run four experiments.
\textbf{E1, controlled repetition}, adds copies of a frame and compares how each attribution method's score per copy changes with how the model's dependence changes (Sections~\ref{sec:adding} and~\ref{sec:e1}).
The other three experiments use natural clips, in which no frame is copied.
\textbf{E2, redundancy}, measures with the model alone how often frames can stand in for each other (Section~\ref{sec:e2}).
\textbf{E3, ranking}, tests whether dilution changes which of two parts of a clip looks more important (Section~\ref{sec:e3}).
\textbf{E4, denser sampling}, samples one part of a clip more densely, with real frames, and repeats the comparison of E1 (Section~\ref{sec:framerate}).

These comparisons are fair only if four conditions hold.
(1)~The model reaches its expected accuracy with our frame sampling, preprocessing and labels (Table~\ref{tab:expected-acc} in Appendix~\ref{app:models}).
(2)~Its output depends on what the frames show, not on the length of the clip when frames are removed, and not on repeated frames as such (Section~\ref{sec:removal} and Appendices~\ref{app:operator} and~\ref{app:videomae}).
(3)~Its prediction stays the same after frames are repeated, so that scores for the same class can be compared; we keep only clips for which it does (Section~\ref{sec:adding}, Table~\ref{tab:e1-data} and Appendix~\ref{app:natural}).
(4)~The model's change $r_I$ depends on which frame is repeated.
If it did not, $r_I$ would say nothing about the target, and an attribution method that ignores what the frames show could match it as well as a correct one.
We check condition~(4) by comparing $r_I$ in the target clips with $r_I$ in the control clips of E1 (Sections~\ref{sec:adding} and~\ref{sec:e1-model}).

\subsection{Models and data}
\label{sec:models}

We use five video classifiers and two datasets.
On UCF101~\citep{soomro2012ucf101}, the appearance of a single frame is often enough to recognise the action.
On Something-Something v2 (SSv2)~\citep{raghav_goyal_0d4c7f22}, the order of the frames matters more.
R3D-50~\citep{kensho_hara_bb74ffbe}, R3D-18 and MC3-18~\citep{tran2018closer} are 3D convolutional networks fine-tuned on UCF101.
V-JEPA2~\citep{mido_assran_c74ff668} is a video transformer, and TRN~\citep{zhou2018temporal} combines the features of single frames with relations between frames.
We test both on SSv2.
V-JEPA2 was trained on SSv2; the released TRN checkpoint was trained on Something-Something v1, which has the same classes (Appendix~\ref{app:models}).
TRN takes 8 frames, and the other models take 16.
We use only videos that the model classifies correctly, and explain the predicted class.
We did not use VideoMAE~\citep{tong2022videomae}.
It processes neighbouring frames in pairs and reacts to any pair of identical frames, whatever the pair shows, so its dependence on a repeated frame does not depend on the frame's content (Appendix~\ref{app:videomae}).

\subsection{Removing frames}
\label{sec:removal}

Shapley values, leave-one-out and the importance $I$ all run the model on clips with some frames removed.
A removal operator should take away what the removed frames show, and change nothing else.
We use two.
\emph{Deletion} takes the frames out, so the clip becomes shorter.
\emph{Freezing} keeps the length: it fills each removed frame once with the nearest kept frame before it and once with the nearest kept frame after it, and averages the model's output over the two filled clips.
Deletion needs a model whose output does not depend on the clip's length, and freezing needs a model whose output is not affected by repeated frames.
We checked both on 500 test videos per model (Appendix~\ref{app:operator}).
We use deletion on MC3-18 and V-JEPA2, and freezing on R3D-50, R3D-18 and TRN.
TRN accepts only 8 frames, so it cannot be checked with shorter clips.
Instead, we compare frozen clips with clips that have the same structure but use neighbouring frames of the video instead of exact repeats, and find only a small effect of the repeats (Appendix~\ref{app:trn-freeze}).
For a given model, the importance $I$ and every removal-based attribution method use the same operator.
The one exception is leave-one-out, which removes a single frame.
It uses deletion on every model that accepts a clip one frame shorter, that is, on all models but TRN (Section~\ref{sec:e1}), because one frame fewer barely changes these models' accuracy (Appendix~\ref{app:length}).
Occlusion, Integrated Gradients and Grad-CAM do not use a removal operator.
With a quarter of the frames removed by its operator, each model keeps 94--100\% of its accuracy on the full clip, and with half removed, 88--99\% (Appendix~\ref{app:models}).

\subsection{Adding copies}
\label{sec:adding}

In E1, each distinct frame of a clip is one content, and we need clips in which one content is shown in more frames while everything else stays as similar as possible.
From each video we build three clips (Figure~\ref{fig:e1-design}; details in Appendix~\ref{app:adding}).
The \textbf{reference clip} shows every content $m_{\mathrm{ref}}$ times, and the \textbf{target clip} shows one content, the target $t$, $m$ times.
The \textbf{control clip} has the same length as the target clip, but gives the extra frames to other contents and shows $t$ as in the reference clip.
So a change in the target's score that appears in the target clip but not in the control clip is caused by repeating the target.
Targets are chosen by the model's importance, never by an attribution method, and copies are exact or have Gaussian noise added.
\begin{figure}[pos=t]
\centering
\includegraphics{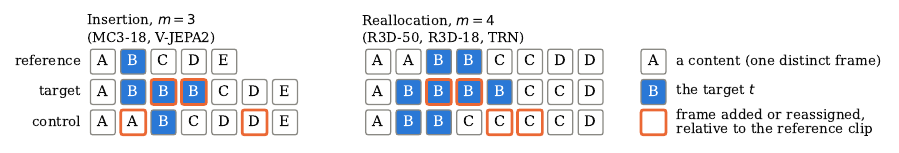}
\caption{The three clips of E1 in the two designs.}
\label{fig:e1-design}
\end{figure}
MC3-18 and V-JEPA2 accept clips of any length and use \textbf{insertion}.
The reference clip is the model's own 16 frames, each shown once ($m_{\mathrm{ref}} = 1$).
The target clip inserts $m - 1$ copies of $t$ next to it, for $m \in \{3, 5, 9\}$, and the control clip instead adds one copy each of $m - 1$ other frames.
R3D-50, R3D-18 and TRN need a fixed length and use \textbf{reallocation}.
The reference clip takes every second frame of the model's input and shows each twice ($m_{\mathrm{ref}} = 2$).
The target clip shows $t$ $m$ times, for $m \in \{4, 6, 8\}$ ($m = 4$ on TRN), and makes room by showing $m - 2$ other contents only once.
The control clip shows the same contents only once, and gives the freed slots to the content the model depends on least.
A video is used only if the model classifies its reference clip correctly.
A target clip and its control clip enter the results (every ratio, slope and inversion count we report) only if the model predicts the same class on both as on the reference clip; we call this check the \textbf{gate}.

\subsection{What we measure}
\label{sec:readouts}

In E1, the content of Section~\ref{sec:attr-requirements} is the target $t$, and the model's change is $r_I = I'(t)/I(t)$, from the target clip and the reference clip.
The change of an attribution method is the \textbf{per-copy ratio} $r_\phi$: the mean score of one copy of $t$ in the target clip, divided by that in the reference clip.
Our main readout, $\boldsymbol{r_\phi / r_I}$, is 1 when an attribution method follows the model and below 1 when it dilutes.
The \textbf{dilution slope} $\beta$ of a target is the slope of a line through the origin fitted to $\log r_\phi$ against $\log(m / m_{\mathrm{ref}})$ over the numbers of copies tested; $\beta = 0$ means that the score per copy does not change, and $\beta = -1$ that the score is split evenly among the copies.
A fall caused by repeating the target makes $\beta$ negative in the target clips but leaves it close to zero in the control clips.
We report medians over targets, with bootstrap 95\% intervals.
An \textbf{inversion} is a ranking error caused by the repetition: a content that the attribution method ranks below the target in the reference clip, by more than its own noise (Appendix~\ref{app:e1-inv}), is ranked above the target in the target clip, although the model still depends on it less than on the target there.
E4 uses the same $r_I$, $r_\phi$ and $\beta$, with $d$ in place of $m / m_{\mathrm{ref}}$ (Section~\ref{sec:framerate}).
E2 measures how much of a group's importance single-frame removal misses (Section~\ref{sec:e2}), and E3 counts inversions between two parts of a clip, compared with guessing (Section~\ref{sec:e3}).

\section{Dilution under controlled repetition (E1)}
\label{sec:e1}

In E1, we use 34 to 265 videos per model, with 57 to 417 targets.
On four models, 78--99\% of target--control pairs pass the gate (Section~\ref{sec:adding}), and on TRN 54\% (Appendix~\ref{app:e1-data}).
We report exact copies; with copies that have a little Gaussian noise added, so that they are not pixel-identical, the median $r_\phi$ of every attribution method differs by at most 0.11, which changes no conclusion (Appendix~\ref{app:noise}).

\subsection{The model's change and how much each attribution method dilutes}
\label{sec:e1-model}

\begin{figure}[pos=t]
\centering
\includegraphics[width=0.78\textwidth]{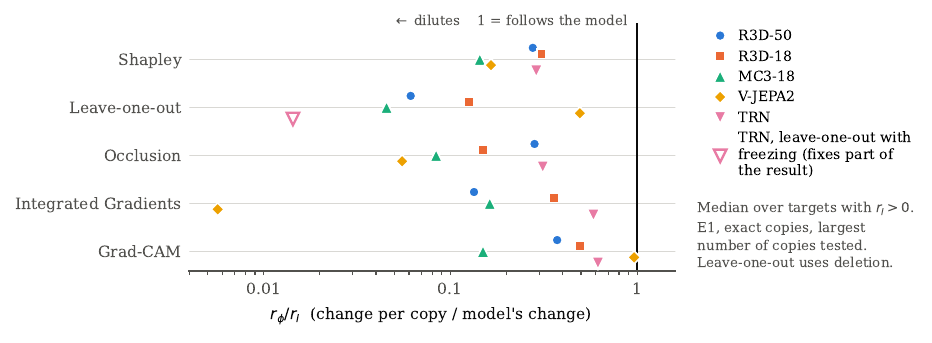}
\caption{Dilution of a repeated frame in E1. Appendix~\ref{app:per-copy} gives every number of copies.}
\label{fig:bias-map}
\end{figure}
Every attribution method gives the repeated target less credit per copy than the model's change implies, on every model except Grad-CAM on V-JEPA2 (Figure~\ref{fig:bias-map}, which shows $r_\phi / r_I$).
At the largest number of copies, the model's change $r_I$ is 0.87 on V-JEPA2 and 1.28, 1.30 and 1.32 on R3D-50, R3D-18 and TRN (Table~\ref{tab:e1-rI}).
On MC3-18, it grows with every copy, to 3.22, because MC3-18 averages its features over time before its classifier, so a target that fills a larger share of the clip weighs more.
In the control clips, $r_I$ falls or stays the same on every model (0.54 to 0.98), so the model's change depends on which content is repeated, as condition~4 requires (Appendix~\ref{app:e1-model}).
Against this change (Figure~\ref{fig:bias-map}), \textbf{Shapley values} keep 0.14--0.31, \textbf{leave-one-out} 0.05--0.49 with deletion and 0.01 on TRN with freezing, and \textbf{occlusion} 0.06--0.31.
\textbf{Integrated Gradients} varies most, from 0.006 on V-JEPA2 to 0.58 on TRN, and \textbf{Grad-CAM} comes closest, at 0.37--0.96 on four models, but keeps only 0.15 on MC3-18, where $r_I$ triples.
Every 95\% interval, from resampling videos, lies below 1, except that of Grad-CAM on V-JEPA2 (0.96 $[0.69, 1.43]$, 41 targets), which cannot be told apart from the model's change (Table~\ref{tab:fig2-ci}).
Shapley values dilute as Proposition~\ref{prop:conflict} predicts; on TRN, they split the score exactly evenly among the copies: with twice the copies, $r_\phi = 0.50$.
Play Fair computes the same quantity as Shapley values with deletion and agrees with them on R3D-50 and MC3-18 (20 videos each); on MC3-18, whose output does not depend on the clip's length, it keeps 0.13 of the model's change, against 0.12 for Shapley values on the same targets (Appendix~\ref{app:playfair}).

The control clips show that, for most attribution methods, repeating the target is what lowers its credit per copy (Appendix~\ref{app:e1-beta}).
The dilution slope $\beta$ of the target is clearly negative, while that of the control stays close to zero, for Shapley values on all five models, for leave-one-out on every model except R3D-18 with deletion (Appendix~\ref{app:loo-freeze}), and for Integrated Gradients and occlusion on most models.
Grad-CAM is different: one copy of the target keeps 54--96\% of its score in the reference clip ($r_\phi = 0.54$--$0.96$), and on R3D-50, MC3-18 and V-JEPA2 about the same share in the control clips, where the target is not repeated (Table~\ref{tab:per-copy}); on R3D-18, only the target clips lose score, so there Grad-CAM does dilute.
On R3D-50 and MC3-18, the model's dependence on the target rises in the target clips and falls in the control clips (Table~\ref{tab:e1-rI}), but Grad-CAM's $r_\phi$ is about the same in both, so on these models its score misses the model's change because it barely reacts to that change, not because the repetition divides it among the copies.
Leave-one-out also depends on the removal operator: with freezing, removing a copy whose neighbours are also copies fills its place with another copy, so the clip does not change and the score is exactly zero, whatever the model computes.
Figure~\ref{fig:bias-map} therefore uses deletion wherever the model allows it; on TRN, which accepts only 8 frames, the effect of freezing cannot be separated from that of the model (Appendix~\ref{app:e1-loo}).

\subsection{Rankings}
\label{sec:e1-rank}

Dilution also changes which content looks more important, most of all under leave-one-out.
An inversion (Section~\ref{sec:readouts}) counts only contents that the model still depends on less than on the target, so every inversion is an error of the explanation (Appendix~\ref{app:e1-inv}).
With deletion, leave-one-out ranks half of these contents above the target in the target clips on R3D-50 and R3D-18, against 0.26 and 0.37 of them in the control clips (Table~\ref{tab:e1-inv}).
Shapley values cause clearly more inversions in the target clips than in the control clips on R3D-18 (0.23 against 0.09) and TRN (0.36 against 0.08; Table~\ref{tab:e1-inv}).
They do not on MC3-18, where the model's dependence on the target more than triples (Table~\ref{tab:e1-rI}), or on V-JEPA2.
Grad-CAM causes more inversions in the target clips than in the control clips on R3D-18, MC3-18 and TRN, while occlusion and Integrated Gradients never cause clearly more inversions in the target clips than in the control clips.

\section{Dilution in natural videos}
\label{sec:natural}

In this section, no frame is copied.
E2 and E3 use MC3-18, R3D-18 and R3D-50 on 158--169 UCF101 test videos, and V-JEPA2 on 68 SSv2 test videos; each clip is the model's own input.
To find runs of similar frames, we embed each frame with DINOv2~\citep{maxime_oquab_f23ff8f7} and cluster the frames hierarchically, measuring how similar two clusters are with Ward linkage~\citep{ward1963hierarchical}.
The clustering starts from single frames and repeatedly merges the two most similar neighbouring clusters, until the whole clip is one cluster; the record of these merges is a tree.
Stopping the merges when $k$ clusters are left splits the clip into $k$ \emph{segments}, each a run of consecutive, similar frames (Appendix~\ref{app:natural}).
Ward linkage makes larger clusters look less similar; this does not matter here, because we stop at a fixed number of segments, but it does for the grouping of Section~\ref{sec:finding-groups}, which stops at a fixed similarity and so uses a different linkage.

\subsection{Natural clips are redundant for the models (E2)}
\label{sec:e2}

E2 shows that in natural clips, the models almost never need any single frame.
If we remove the frames one at a time and add up the drops in probability, we get only $-0.07$ to $0.02$ of the clip's total contribution, $I(N) = v(N) - v(\emptyset)$ (medians over videos).
We also remove together the four frames that an attribution method ranks highest, and in each video keep the attribution method whose four frames lower the output most; even then, 0.75 (V-JEPA2) to 0.95 (R3D-50) of $I(N)$ remains.
So the evidence is spread over several frames that can stand in for each other.
We call the share of a group's importance that single-frame removal misses its \textbf{redundancy}, $\mathrm{Red}(G) = 1 - \sum_{i \in G} I(\{i\}) / I(G)$.
It grows with the size of the group, and for groups of 5--8 frames it is 0.56 on MC3-18, 0.81--0.83 on the R3D models and 0.93 on V-JEPA2 (Appendix~\ref{app:e23}).
Removal-based attribution methods miss this redundant evidence.
For occlusion, the summed score of a group, divided by the group's importance, falls from 1.01 for groups with $\mathrm{Red} < 0.25$ to 0.08 for $\mathrm{Red} \ge 0.75$ on R3D-18, and from 1.10 to 0.50 on V-JEPA2.
So natural clips contain what E1 builds by hand, evidence in several frames that stand in for each other; E3 asks whether this changes which part looks more important.

\subsection{Dilution changes which part of a natural clip looks more important (E3)}
\label{sec:e3}

E3 asks whether dilution changes which of two parts of a clip looks more important.
It does: with Shapley values, the more important part is ranked below the other part significantly more often when it is the longer of the two, on V-JEPA2, R3D-50 and R3D-18.
We split each clip into $k = 4$ and, separately, $k = 8$ segments.
For each segment, we measure how much the model depends on it as a whole by its exact group Shapley value, which treats each segment as one player (Section~\ref{sec:which-groups}).
We then take the pairs of segments $(A, B)$ in which $A$ clearly matters more: its group value is above 0.02 and exceeds that of $B$ by more than 0.02.
Here, an attribution method makes an \emph{inversion} when it gives the frames of $B$ a higher mean score than the frames of $A$.
We compare two kinds of pairs: pairs in which $A$ has at least twice as many frames as $B$, and pairs in which $A$ and $B$ have about the same number of frames.
To judge an inversion rate, we compare it with guessing, which would get the order wrong about half the time.
We measure this \emph{chance level} directly: we shift the video's frame scores along the clip by every possible number of frames, so that each score lands on a different frame, and take the share of these shifts that give an inversion (Appendix~\ref{app:natural}).
For Shapley values, the chance level is 0.47--0.55.
The \emph{gain} of an attribution method is the chance level minus its inversion rate, that is, how much better than guessing it orders the two parts.
On V-JEPA2 with $k = 4$, Shapley values make inversions in 0.42 of the pairs in which $A$ is longer, against 0.25 of the pairs of equal size.
Their gain over guessing is therefore 0.20 lower when the more important part is the longer one (95\% interval $[-0.33, -0.06]$, from resampling videos); this is not exactly $0.42 - 0.25$, because the two kinds of pairs have slightly different chance levels.
With $k = 8$, the inversion rates are 0.32 against 0.19 on V-JEPA2, 0.28 against 0.15 on R3D-50, and 0.16 against 0.11 on R3D-18, and in each case the gain is significantly lower when $A$ is the longer part (Appendix~\ref{app:e23}).
MC3-18 shows no effect, because its segments have about the same group value, so there is no clearly more important part for dilution to hide.
The other attribution methods show the effect less consistently, most clearly occlusion on V-JEPA2.
The yardstick here is the group Shapley value, which describes the model but is not a value-free ground truth and is also the basis of our remedy; E1 and E4 use the importance instead.

\subsection{Denser sampling with real frames (E4)}
\label{sec:framerate}

E4 shows that on V-JEPA2, sampling one part of a clip more densely, with real frames, also dilutes the Shapley values of its frames, while the model depends on that part as before.
We split the model's 16 frames into four segments of four, and take the segment with the largest group Shapley value as the target.
We replace its 4 frames with $4d$ frames sampled evenly over the same stretch of the video ($d = 2, 3$).
The control clip does the same with the least important segment.
The clip becomes longer, so only MC3-18 (49 videos) and V-JEPA2 (29 videos) can be used.
On V-JEPA2, the model's dependence on the target segment barely changes ($r_I = 0.96$ at $d = 2$ and $0.94$ at $d = 3$).
But the Shapley value of each of its frames falls to $r_\phi = 0.67$ of its value in the original clip at $d = 2$, and to $0.49$ at $d = 3$.
Its dilution slope, here against $\log d$, is $-0.50$ $[-0.84, -0.29]$, against $+0.06$ when the control segment is sampled more densely.
Some videos are too short to supply enough distinct frames, so a few frames repeat (Appendix~\ref{app:natural}).
On the 25 clips at $d = 2$ that use only distinct frames, $r_\phi$ is also 0.67, so the dilution does not come from identical frames.
At $d = 3$, Shapley values rank segments with a smaller group value above the target segment in 0.41 $[0.28, 0.53]$ of comparisons, against 0.26 in the original clip.
Occlusion gives the frames of the denser segment almost no score ($r_\phi = 0.04$).
Leave-one-out, Integrated Gradients and Grad-CAM also give these frames less credit, but for Grad-CAM and Integrated Gradients most of this fall also appears in the control clip, as in E1 (Appendix~\ref{app:natural}, Table~\ref{tab:fr-methods}).
On MC3-18, $r_\phi$ of the Shapley values falls to 0.73 at $d = 2$ and 0.62 at $d = 3$, while $r_I$ is 0.90.
But part of this fall also appears when the control segment is sampled more densely, and the ranking does not change, because the segments of MC3-18 matter almost equally (Appendix~\ref{app:natural}).

\section{Group attribution: a remedy for dilution}
\label{sec:groups}

Our remedy gives credit to groups of frames instead of single frames.
The groups are chosen so that frames that show the same content fall in the same group.
Each group receives one score, and every frame of the group displays that score.
In the example of Section~\ref{sec:intro}, the four frames of the held view form one group, which receives the full credit of 1, and each of the four frames displays 1.

\subsection{Group Shapley values}
\label{sec:which-groups}

We split the clip into groups, forming a partition $\mathcal{G}$, and treat the groups as the players of a new game, the \emph{group game} $u$ of the clip.
In it, a set of groups $\mathcal{T} \subseteq \mathcal{G}$ has the value $u(\mathcal{T}) = v\bigl(\bigcup_{G \in \mathcal{T}} G\bigr)$, where the union $\bigcup_{G \in \mathcal{T}} G$ is the set of all frames that belong to a group in $\mathcal{T}$.
So $u(\mathcal{T})$ is the model's output when exactly the frames of these groups are kept; for example, with the groups $\{a\}, \{b\}, \{c\}$, $u(\{\{a\}, \{b\}\}) = v(\{a, b\})$.
A group is always kept or removed as a whole, so its Shapley value $\Psi_G$ in this game is not divided among its frames.
This value is in general not the sum of the frame-level Shapley values of its frames.
For example, take two identical frames $a_1, a_2$ and a frame $b$, with $v = 1$ when $b$ and at least one of $a_1, a_2$ are present, and $v = 0$ otherwise.
The group $\{a_1, a_2\}$ then receives $1/2$, while $\phi_{a_1} + \phi_{a_2} = 1/3$.
Grouping helps only Shapley values (Appendix~\ref{app:other-groups}).
For leave-one-out, removing a whole group gives its importance $I(G)$, which is the yardstick itself, so it cannot be tested against it.
For Integrated Gradients and Grad-CAM, the natural score of a group is the sum of its frame scores, so grouping adds nothing.
This sum does not follow the model either: for $m$ copies, it stays the same if the copies split the score among themselves, and grows $m$ times if each copy keeps its score, whatever the model's change $r_I$.
The next proposition compares a clip $x$ with a clip $x'$ whose groups may hold more frames, for example $x$ with a frame repeated, as in E1, or with a part sampled more densely, as in E4.
Each group $G$ of $x$ is matched to the group $G'$ of $x'$ that shows the same content.
For example, if $x$ has the groups $\{a\}, \{b\}, \{c\}$, and $x'$ shows $a$ in three frames, $a_1, a_2, a_3$, then $x'$ has the groups $\{a_1, a_2, a_3\}, \{b\}, \{c\}$; we match $\{a\}$ to $\{a_1, a_2, a_3\}$, $\{b\}$ to $\{b\}$ and $\{c\}$ to $\{c\}$.
A set of groups $\mathcal{T}$ of $x$ is matched to the set $\mathcal{T}'$ of their matched groups; for example, $\{\{a\}, \{b\}\}$ is matched to $\{\{a_1, a_2, a_3\}, \{b\}\}$.

\begin{proposition}[Group values do not depend on the number of frames in a group]
\label{prop:group}
Let $x$ and $x'$ be two clips with partitions $\mathcal{G}$ and $\mathcal{G}'$ into the same number of groups, matched one to one, $G \mapsto G'$, and let $u$ and $u'$ be their group games.
Let $\delta \ge 0$ be such that $|u'(\mathcal{T}') - u(\mathcal{T})| \le \delta$ for every set of groups $\mathcal{T} \subseteq \mathcal{G}$ and its matched set $\mathcal{T}'$.
Then $|\Psi'_{G'} - \Psi_G| \le 2\delta$ for every group $G \in \mathcal{G}$.
In particular, if $\delta = 0$, every group keeps its value.
\end{proposition}

The proof is in Appendix~\ref{app:group-proof}.
To apply it, let $x'$ be $x$ with one content shown in $m$ times as many frames, all in one group.
Then $\delta$ is the largest change in the model's output caused by showing the content in more frames, over all choices of which groups are kept.
If $\delta = 0$, frame-level Shapley values still divide the content's credit by $m$ (Proposition~\ref{prop:split}), but the group keeps its value, and so does every frame that displays it.
The group's importance $u(\mathcal{G}) - u(\mathcal{G} \setminus \{G\})$ is also unchanged, so $r_I = 1$, and the displayed score meets Equation~\ref{eq:requirement}.
If $\delta > 0$, the proposition only limits how much the group value can change; nothing makes it change by the factor $r_I$.

\subsection{Finding the groups}
\label{sec:finding-groups}

For a new video, the groups must be estimated from the frames.
We build the DINOv2 tree of Section~\ref{sec:natural} again, but with \textbf{average linkage}~\citep{sokal1958statistical}, in which the distance between two clusters is the mean distance between their frames.
Each merge in the tree is placed at a \emph{height}, the distance between the two clusters it joins, and we never join two clusters whose distance is larger than a fixed threshold $\tau$, so the number of groups depends on the video.
With average linkage, a run of similar frames merges at about the same height however many frames it spans, so when a part of the video is sampled more densely, its group grows instead of splitting; with Ward linkage, the merge height grows with the size of the clusters, so a fixed threshold splits a longer run.
$\tau$ is set once per model, on videos that the tests do not use, so that the median clip has half as many groups as frames (8 for 16 frames, 4 on TRN), as many as the fixed windows below, which makes all groupings about equally coarse.
We compute the exact group Shapley value $\Psi_G$ of each group by evaluating the model on every set of groups, which is $2^8 = 256$ sets for 8 groups, so we keep the number of groups between 2 and 8 (Appendix~\ref{app:groups}).
We call the scores that the frames display \textbf{broadcast scores}, and judge them like a frame-level attribution method, by $r_\phi / r_I$.
We compare this grouping with three others.
\textbf{Fixed windows} split the clip into windows of consecutive frames, either a fixed number of windows (8, or 4 on TRN and on V-JEPA2 in E1) or windows of a fixed width (4 frames, or 2 on TRN).
The other two groupings each change one choice of ours: one cuts the same average-linkage tree into a fixed number of groups instead of at a distance threshold, and the other cuts a tree built with Ward linkage instead of average linkage at a distance threshold.

\subsection{Results}
\label{sec:group-results}

\begin{figure}[pos=t]
\centering
\includegraphics[width=0.78\textwidth]{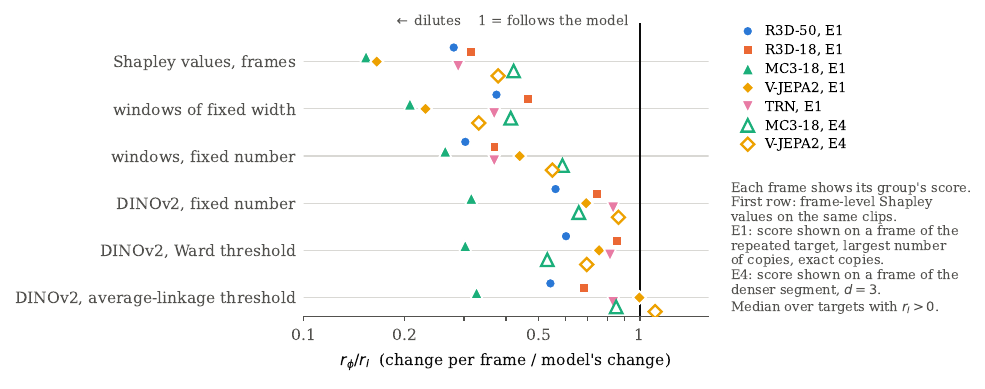}
\caption{Broadcast group scores against the model's change, one row per grouping. The numbers of videos are in Appendix~\ref{app:groups-details}.}
\label{fig:groups}
\end{figure}

Grouping with the average-linkage threshold removes most of the dilution (Figure~\ref{fig:groups}).
Its broadcast scores have $r_\phi / r_I = 0.54$--$1.00$ on the E1 clips of four of the five models, and 0.85 (MC3-18) and 1.11 (V-JEPA2) on the E4 clips, against 0.17--0.32, 0.42 and 0.38 for frame-level Shapley values on the same clips.
On V-JEPA2, the broadcast scores follow the model in both tests, with 1.00 in E1 and 1.11 in E4.
These E1 clips are a subset of those of Section~\ref{sec:e1}, so the frame-level values differ slightly from Figure~\ref{fig:bias-map}.
Part of the reason the grouping works is that copies are identical frames, so DINOv2 gives them identical embeddings, and every DINOv2 grouping puts all copies of the target into one group.
Groups built by hand, with one group for all frames of each content, agree with the average-linkage grouping: on every model, the $r_\phi$ of the target differs by at most 0.05 between the two (Appendix~\ref{app:groups}).

The exception is MC3-18 on the E1 clips, with only 0.33 (frame-level: 0.15): at nine copies, its median $r_I$ is 3.41, while the broadcast score has $r_\phi = 1.10$.
On R3D-50 and R3D-18, $r_\phi / r_I$ is 0.54 and 0.68.
So group values do not divide credit, but on some models they rise less than the model's change.
The two measure different things: the group value averages the content's contribution over subsets of the other groups, while $r_I$ measures it only against the full clip; their medians agree within 0.25 on four models, but not on MC3-18 (Appendix~\ref{app:reference}).

Fixed windows dilute almost as much as frame-level Shapley values, with $r_\phi / r_I = 0.21$--$0.46$ on the E1 clips; they split the target's copies over 1.5 to 4.5 windows on average.
The grouping must also adapt to the sampling density.
Proposition~\ref{prop:group} is about whether a group keeps its value, so here we ask whether $r_\phi$ itself, not divided by $r_I$, stays at 1.
Over all targets, only the average-linkage threshold keeps $r_\phi$ within 0.07 of 1 in all seven tests (five models in E1 and two in E4; Appendix~\ref{app:groups}).
A fixed number of DINOv2 groups and the Ward threshold manage this for copies on four models, but not for denser sampling: on V-JEPA2, their $r_\phi$ falls to 0.79--0.89 and 0.63.

Broadcast scores also keep the ranking.
We measure the \emph{share of inversions}: of the contents that could invert (Section~\ref{sec:readouts}), the fraction that are ranked above the target.
In the E1 target clips, it is 0.01--0.04 with the average-linkage grouping on TRN, R3D-18 and R3D-50, against 0.13--0.36 for frame-level Shapley values and 0.25--0.33 for windows, with non-overlapping 95\% intervals.
On V-JEPA2, it falls from 0.19 for frame-level Shapley values to 0.08 for the grouping, but the 95\% intervals overlap, so this difference is not clear; on MC3-18, inversions are rare for every attribution method.
In E4 on V-JEPA2, densifying the target segment leaves the inversions of the grouping at 0.23, but raises those of frame-level Shapley values to 0.41.
Ties between frames of one group do not count as inversions, which favours coarse groups, but 75--100\% of the target's group are its own copies.
Deletion and insertion curves do not depend on ties (Appendix~\ref{app:curves}).
They remove, or add back, the groups of a clip one at a time, in the order of a ranking, and record the probability of the predicted class; a good ranking makes it fall fast when groups are removed and rise fast when they are added back.
On the clips of E2 and E3, we rank the same average-linkage groups in twelve ways: by their group Shapley values, by the mean or the sum of the frame scores in the group, for each of five frame-level attribution methods, and at random.
On all four models, the group Shapley values give both the fastest fall and the fastest rise, and beat each of the other eleven rankings by a margin whose 95\% interval excludes zero.
When single frames, not groups, are removed one at a time, frame-level Shapley values order them slightly better than broadcast scores, so grouping gives a better ranking of the groups, not of single frames.
The groups have about 2.5 frames each, close to 8 windows of 2 frames, which still dilute, so the coarser resolution alone does not remove dilution.
Exact group values need 2 to 55 times fewer model evaluations per clip than frame-level Shapley values sampled from 64 or 32 random orderings (Appendix~\ref{app:groups}).

\section{Related work}
\label{sec:related}

\textbf{Attribution for video models.}
Attribution methods for video classifiers extend image methods to the time axis, with perturbations across space and time~\citep{zhenqiang_li_45594fd6, zhenqiang_li_7ef0b643}, occlusion adapted to 3D convolutional networks~\citep{tomoki_uchiyama_b5106143}, removal-based explanations collected in one framework~\citep{f__xavier_gaya_morey_82e6f4cd}, and gradient- and attention-based maps~\citep{ramprasaath_r__selvaraju_bb3d7670, zerui_wang_6183c62e}, which \citet{avinab_saha_e5427afc} compare on action recognition.
Play Fair~\citep{will_price_ec92d5a0}, the closest to our work, defines frame-level Shapley values for video models, and an audit of attribution for echocardiography video models reports attributions that are spread over time~\citep{hyunkyung_han_75679c56}.
These works ask where in a video the evidence lies; we ask how a frame's score depends on how many frames show the same evidence.
\textbf{Shapley values with redundant features, and groups.}
For tabular data, Shapley-based explanations are known to mislead when features are dependent~\citep{kumar2020problems, aas2021explaining}.
Most work on this problem changes how features are removed~\citep{aas2021explaining}, which changes the value function but keeps one player per feature, so Proposition~\ref{prop:split} still applies.
Owen values~\citep{owen1977values} share credit first among given groups of players, and groupShapley~\citep{jullum2021groupshapley} uses given groups of features as players; our group values are of this kind, but in video the groups are not given, and their size changes with the sampling of the clip.
\textbf{Redundancy in video.}
Video models' use of temporal information has been analysed directly~\citep{de_an_huang_7d745de8}, and efficient video models exploit temporal redundancy by compressing frames or tokens~\citep{haixin_huang_6600015c, janghoon_cho_62c5bc88}.
We instead measure redundancy with the model itself, and show that removal-based attribution methods lose the redundant evidence (Section~\ref{sec:e2}) and that efficient attribution methods divide the credit of repeated evidence among its frames (Sections~\ref{sec:problem} and~\ref{sec:e1}).

\section{Conclusion and limitations}
\label{sec:conclusion}
\label{sec:limitations}

A frame-level attribution method gives one score per frame, so when the same evidence is shown in more frames, its scores depend on the number of frames as well as on the model.
We called this frame-count bias, measured it against the model's own change, and proved that attribution methods whose scores add up to a fixed total must dilute.
In controlled experiments on five video models, every attribution method we tested diluted, except Grad-CAM on V-JEPA2, and for most of them the control clips showed that repeating the evidence caused it.
In natural videos, the model almost never needs a single frame, a more important part of a clip is ranked below a less important one more often when it is the longer one, and on V-JEPA2, sampling a part more densely lowers the credit of each of its frames while the model depends on it as before.
Group Shapley values, with groups of similar frames found by DINOv2 and a fixed average-linkage threshold, removed most of this dilution, unlike fixed windows; they also kept the ranking where frame scores lost it, ordered the groups of natural clips best in deletion and insertion curves, and needed fewer model evaluations.
In practice, the frame scores of current attribution methods should not be compared across parts of a video with different numbers of frames.

\paragraph{Limitations.}
Our yardsticks come from the model: the importance $I$ measures a content only against the full clip, and E3 ranks segments by group Shapley values, which our remedy also uses.
With a yardstick that averages over subsets, frame-level Shapley values still dilute on every model, but the two yardsticks disagree on MC3-18 (Appendix~\ref{app:reference}).
Broadcast group scores do not follow a model that, like MC3-18, itself depends more on evidence shown more often, and they coarsen the explanation to about 2.5 frames per group.
We test five models, each on one dataset, and only correctly classified videos; V-JEPA2 has the smallest samples (29--68 videos), Play Fair ran on 20 videos of each of two models, and E4 uses only MC3-18 and V-JEPA2.
The only available TRN checkpoint of its authors was trained on Something-Something v1, not on our SSv2 test videos; it classifies 29.4\% of them correctly, and its E1 results rest on 245 videos (Appendix~\ref{app:models}).
On TRN, leave-one-out can only use freezing, which fixes part of its result, and exact repeats lower the output slightly, by 0.007--0.014 in probability (Appendix~\ref{app:trn-freeze}).
We have not tested the sensitivity to the threshold $\tau$, one value per model; on longer clips, the groupings often reach the limit of 8 groups, and the target's group can contain different frames in the reference and target clips.
Our ranking readout does not count ties within a group as inversions, which favours coarse groups; deletion and insertion curves avoid ties, but show only that group values order whole groups better (Appendix~\ref{app:curves}).
On V-JEPA2, Integrated Gradients scores do not add up to the logit change even with 256 steps (checked on only 4 videos), so Proposition~\ref{prop:conflict} does not explain its dilution there (Appendix~\ref{app:ig-steps}); on TRN, the step check could not be run.

\printcredits

\section*{Funding}
This research did not receive any specific grant from funding agencies in the public, commercial, or not-for-profit sectors.

\section*{Declaration of competing interest}
The author declares no known competing financial interests or personal relationships that could have appeared to influence the work reported in this paper.

\section*{Data availability}
The code used to run the experiments and produce the figures and tables is available at \url{https://github.com/sleekEagle/frame_attribution}.
The video datasets used in this work, UCF101 and Something-Something v2, are publicly available from their original sources.

\section*{Declaration of generative AI and AI-assisted technologies in the manuscript preparation process}
During the preparation of this work, the author used Claude (Anthropic) to improve the clarity and readability of the text and to help with formatting the manuscript.
The research ideas, the study design, the experiments and the interpretation of the results are the author's own.
After using this tool, the author reviewed and edited the content as needed and takes full responsibility for the content of the published article.

\bibliographystyle{cas-model2-names}
\bibliography{main}

\clearpage
\appendix
\renewcommand{\thesection}{\AlphAlph{\value{section}}}
\makeatletter\def\@Alph#1{\AlphAlph{\number#1}}\makeatother
\renewcommand{\thefigure}{\thesection.\arabic{figure}}
\renewcommand{\thetable}{\thesection.\arabic{table}}
\renewcommand{\theequation}{\thesection.\arabic{equation}}
\renewcommand{\theHsection}{\arabic{section}}
\makeatletter\@addtoreset{table}{section}\@addtoreset{figure}{section}\makeatother
\renewcommand{\theHtable}{\theHsection.\arabic{table}}
\renewcommand{\theHfigure}{\theHsection.\arabic{figure}}
\renewcommand{\theHequation}{\theHsection.\arabic{equation}}
\let\appsection\section
\renewcommand{\section}{\FloatBarrier\appsection}

\section{The limits of importance}
\label{app:importance}

Importance looks at one situation only: the content is removed while every other frame is present.
It therefore has two limits.
First, it under-reports content that other content backs up: if two different parts of a clip each show enough evidence for the prediction, removing one leaves the other, and both have low importance.
Second, the importances of different contents need not add up to the change in output between the full clip and the empty clip, so importance is not a division of the output.
Neither limit affects our use of it.
We use importance only to ask whether the model's dependence on a content changes when the content is shown in more frames, and for this we need a quantity that is computed from the model alone and that does not change only because the content is split into more frames.
Importance has both properties.
We also repeated our main comparison for Shapley values with a second yardstick in place of importance: the group Shapley value of the content.
It treats all frames of the content as one player, so it is never split among them, and it averages the content's contribution over all subsets of the other frames, instead of measuring it only against the full clip.
With this yardstick, frame-level Shapley values still dilute on every model (Appendix~\ref{app:reference}).

Our requirement (Equation~\ref{eq:requirement}) reads a frame's score as the score of the evidence the frame shows.
Another reading is possible: a frame's score as the frame's own share of the output.
Under that reading, splitting the credit evenly among copies is correct, and dilution is not an error.
But a frame's score then depends on how many frames show the same evidence, so frames from parts of different length cannot be compared.
Frame scores are used for exactly this comparison, for example to find the moment of a video that mattered most, so we adopt the first reading.

\section{Proof of Proposition~\ref{prop:conflict}}
\label{app:conflict-proof}

The content has $|C|$ frames in $x$ and $|C'| = m\,|C|$ frames in $x'$.
We assume that the mean score $\bar\phi_C$ of the content in $x$ is not zero, so that $r_\phi$ is defined.
The empty-clip value $v(\emptyset) = 1/K$ is the same for both clips.

\paragraph{The condition.}
\emph{Step 1: write each mean score as a sum divided by a count.}
The mean score of one frame of the content is its summed score divided by its number of frames:
\begin{equation*}
  \bar\phi_C = \frac{1}{|C|} \sum_{i \in C} \phi_i, \qquad
  \bar\phi'_{C'} = \frac{1}{m\,|C|} \sum_{i \in C'} \phi'_i .
\end{equation*}

\emph{Step 2: divide the two means.}
The factor $|C|$ cancels, and the factor $m$ remains, because $x'$ has $m$ times as many frames of the content:
\begin{equation*}
  r_\phi = \frac{\bar\phi'_{C'}}{\bar\phi_C} = \frac{\sum_{i \in C'} \phi'_i}{m \sum_{i \in C} \phi_i} .
\end{equation*}

\emph{Step 3: set $r_\phi$ equal to $r_I$.}
Multiplying both sides by the denominator gives
\begin{equation}
  r_\phi = r_I \iff \sum_{i \in C'} \phi'_i = m\, r_I \sum_{i \in C} \phi_i .
  \label{eq:conflict-sum}
\end{equation}
So the summed score of the content must grow by the factor $m\, r_I$.

\emph{Step 4: use efficiency to find the summed score of the content.}
Efficiency says that the scores of all frames add up to $v(N) - v(\emptyset)$.
We split the frames into those inside the content and those outside it, whose scores add up to $R$:
\begin{equation*}
  \sum_{i \in C} \phi_i + R = v(N) - v(\emptyset)
  \quad\Longrightarrow\quad
  \sum_{i \in C} \phi_i = v(N) - v(\emptyset) - R .
\end{equation*}
The same argument in $x'$ gives $\sum_{i \in C'} \phi'_i = v(N') - v(\emptyset) - R'$.
In words, the content receives what is left of the fixed total after the other frames have received their share.

\emph{Step 5: insert these sums into Equation~\ref{eq:conflict-sum}.}
This gives
\begin{equation*}
  r_\phi = r_I \iff v(N') - v(\emptyset) - R' = m\, r_I \bigl( v(N) - v(\emptyset) - R \bigr),
\end{equation*}
which is the condition of the proposition.
The steps hold in both directions, so the condition is also sufficient.

\paragraph{The whole clip.}
Now let the content be the whole clip, $C = N$.
Then every frame of $x$ shows the content, and $x'$ has $|N'| = m\,n$ frames, all of which show the content.
We assume $v(N) \ne v(\emptyset)$, so that $r_\phi$ and $r_I$ are defined.

\emph{Step 1: there are no frames outside the content.}
The set $N \setminus C$ is empty, so $R = 0$, and in the same way $R' = 0$.

\emph{Step 2: find the summed score of the content.}
By Step 4 above, with $R = R' = 0$,
\begin{equation*}
  \sum_{i \in N} \phi_i = v(N) - v(\emptyset), \qquad
  \sum_{i \in N'} \phi'_i = v(N') - v(\emptyset) .
\end{equation*}
Every frame belongs to the content, so the content receives the whole total.

\emph{Step 3: find the mean score of one frame.}
Dividing each total by the number of frames gives
\begin{equation*}
  \bar\phi_N = \frac{v(N) - v(\emptyset)}{n}, \qquad
  \bar\phi'_{N'} = \frac{v(N') - v(\emptyset)}{m\,n},
  \qquad\text{so}\qquad
  r_\phi = \frac{v(N') - v(\emptyset)}{m\,\bigl(v(N) - v(\emptyset)\bigr)} .
\end{equation*}

\emph{Step 4: find the importance of the content.}
Removing the whole content removes every frame and leaves the empty clip.
So, by Equation~\ref{eq:importance},
\begin{equation*}
  I(N) = v(N) - v(N \setminus N) = v(N) - v(\emptyset), \qquad
  I'(N') = v(N') - v(\emptyset),
  \qquad\text{so}\qquad
  r_I = \frac{v(N') - v(\emptyset)}{v(N) - v(\emptyset)} .
\end{equation*}

\emph{Step 5: compare Steps 3 and 4.}
The expression for $r_\phi$ in Step 3 is the expression for $r_I$ in Step 4 divided by $m$, so $r_\phi = r_I / m$. \hfill $\square$

When the content is the whole clip, the total of the scores and the importance are the same quantity, $v(N) - v(\emptyset)$, which the model fixes.
Denser sampling changes only the number of frames that share it.
For example, let $v(N) - v(\emptyset) = 0.8$ for a clip of 8 frames, so that each frame receives 0.1.
If the clip is sampled twice as densely ($m = 2$) and the model's output does not change ($r_I = 1$), the 16 frames share the same 0.8, and each receives 0.05.
Then $r_\phi = 0.05 / 0.1 = 0.5 = r_I / 2$.

\section{How each attribution method depends on the number of frames}
\label{app:methods}

\paragraph{Shapley values.}
The frames of a perfectly still shot are interchangeable: whichever of them is kept, together with the same other frames, the clip looks the same to the model.
Proposition~\ref{prop:split} (Section~\ref{sec:why}) shows that such frames share the credit equally, and that frames that are only nearly interchangeable, such as those of a slow movement, share it nearly equally.
Its proof is in Appendix~\ref{app:proofs}.

\paragraph{Play Fair.}
Play Fair~\citep{will_price_ec92d5a0} attributes a video model's prediction to its frames with \emph{Element Shapley Values}.
These are the Shapley values of the frames for the value function $v$ of Section~\ref{sec:problem}, with removed frames simply taken out of the clip: the model is run on the kept frames in their temporal order, and the empty clip receives the class prior.
Play Fair differs from our Shapley values computed in the same way only in how the sum over subsets is estimated: it draws a fixed number of subsets of each size, building the subsets of one size from those of the size below, while we either compute the sum exactly, for clips of up to 12 frames, or average over random orderings of the frames~\citep{javier_castro_28f89a07}.
We confirm empirically that the two agree by running the authors' code on two models (Appendix~\ref{app:playfair}).
In the original work, Play Fair is applied on Something-Something v2 to two models that can be evaluated on any subset of frames: TSN, which accepts any number of frames by itself, and a multi-scale TRN with a separate classifier for each number of frames, trained separately and combined at inference; we apply it to models that accept clips of different lengths (Section~\ref{sec:removal}).

\paragraph{Leave-one-out and occlusion.}
The sum of the single-frame leave-one-out scores can be far smaller than the importance of the content, $\sum_{i \in C} \phi_i \ll I(C)$.
In natural videos, we measure this gap as the redundancy of a group of frames (Section~\ref{sec:e2}).
For some ways of handling removed frames, part of this result holds by construction, independently of the model (Appendix~\ref{app:loo-freeze}).
The occlusion score also contains the model's response to the inserted flat frame, which does not depend on redundancy.
On MC3-18 and TRN, this response consistently lowers the output, and it dominates the occlusion score of content the model barely depends on. On R3D-50, R3D-18 and V-JEPA2, it has no consistent direction, but it is often as large as the content's importance itself (Appendix~\ref{app:flat-frame}).
It makes occlusion a less direct test of dilution than leave-one-out.

\paragraph{Integrated Gradients.}
Integrated Gradients scores pixel $p$ by $\mathrm{IG}_p = (x_p - \bar{x}_p) \int_0^1 \partial_p F(\bar{x} + \alpha (x - \bar{x}))\, d\alpha$, where $F$ is the logit of class $c$ and the baseline $\bar{x}$ is a clip of flat frames; a frame's score is the sum over its pixels, and the scores add up to $F(x) - F(\bar{x})$.
When every frame is shown $m$ times, the mean score changes by $1/m$ of the change in $F(x) - F(\bar{x})$.
This equals $r_I / m$ only if the logit difference changes by the same factor as the probability difference, which holds approximately when the output barely changes with the number of frames.
When the content is only part of the clip, completeness fixes only the total.
The straight-line path scales all frames together and never reaches a clip in which one copy is present and the others are absent, so the split among the copies is set by the model's gradients along the path.
Consistent with this, Integrated Gradients dilutes on every model, by very different amounts: one copy keeps 0.006 of the model's change on V-JEPA2 and 0.58 on TRN.

\paragraph{Grad-CAM.}
Grad-CAM scores time step $t$ by $L_t = \mathrm{ReLU}(\sum_k \alpha_k \overline{A^k_t})$.
For a layer with activation maps $A^k$, it averages the gradient $\partial F / \partial A^k$ over all positions to obtain weights $\alpha_k$, and $\overline{A^k_t}$ is the activation at $t$ averaged over space.
It removes no frames and has no completeness property, so nothing in its definition couples the scores of different frames, and a copy, whose activations are similar to those of the original frame, receives a similar score.
The architecture can still divide the score.
Our 3D convolutional networks average their features over time before the classifier, and V-JEPA2 pools its tokens with attention weights that sum to one, so the gradient at each position shrinks as the number of positions grows, and if every frame is shown $m$ times, every Grad-CAM score falls by about the factor $m$.
Directly before average pooling and a linear classifier, and without the ReLU, Grad-CAM reduces to class activation mapping~\citep{bolei_zhou_cam}: its scores then add up to a fixed multiple of the logit minus the classifier's bias, and Proposition~\ref{prop:conflict} applies exactly.
With a ReLU, an intermediate layer, or convolutions that mix neighbouring frames, the effect is only approximate, but on MC3-18 the score of every frame still falls by slightly more than $m$ (Appendix~\ref{app:whole-repeat}).
When only part of the clip is repeated, the number of positions grows less, so the division is weaker.
In our experiments, Grad-CAM comes closest to the requirement: one copy keeps 0.15--0.96 of the model's change, least on MC3-18, whose dependence on the target triples while the score of a copy does not follow; on V-JEPA2, the value of 0.96 cannot be told apart from 1 (Table~\ref{tab:fig2-ci}).
Two caveats apply: in 3D convolutional networks the activation at time $t$ also depends on neighbouring frames, and the weights $\alpha_k$ are pooled over the whole clip, so they can change when frames are added.

\section{Choosing the removal operator}
\label{app:operator}

We test the requirements of both operators with two checks on 500 test videos per model (Appendix~\ref{app:length}).
The first samples $T$ evenly spaced frames, for $T$ from 1 to 24.
Each added frame adds a little content, so accuracy should change smoothly with $T$; a sudden jump points to a reaction to the length itself.
The second separates length from content: it shows the same $k$ frames as a short clip and as a 16-frame clip in which each frame is repeated, for example $(A, B, C)$ and $(A, A, A, A, A, A, B, B, B, B, B, C, C, C, C, C)$.
If the two clips are about equally accurate, the model reacts neither to the length nor to the repetition, and we use deletion.
If the short clip is much less accurate, the model reacts to the length, and we use freezing.
If the clip with repeated frames is less accurate, the model reacts to the repetition, and we do not use it.
\begin{itemize}
  \item \textbf{MC3-18 and V-JEPA2} use deletion. MC3-18's accuracy is flat from 3 to 24 frames, and V-JEPA2's rises smoothly up to 10 frames and is flat after that. With the same frames, the two clips differ by at most 0.4 points on MC3-18 and 3.8 points on V-JEPA2.
  \item \textbf{R3D-50 and R3D-18} use freezing. Their accuracy jumps at some lengths, for example by 28.4 points between 8 and 9 frames on R3D-50, because of how their layers reduce the number of time steps. With the same frames, the short clip is up to 55 points (R3D-50) and 30 points (R3D-18) less accurate, while the clip with repeated frames stays within 3 points of the original from 4 frames on.
  \item \textbf{VideoMAE} is not used. With 8 frames, the clip with repeated frames reaches 45.6\% and the short clip 66.4\%.
  \item \textbf{TRN} uses freezing, because it accepts exactly 8 frames, so deletion and the short clip are impossible. With 4 frames each shown twice, its accuracy falls from 29.4\% to 25.9\%, and its reallocation reference keeps the prediction less often than on the R3D models (Appendix~\ref{app:adding}). This fall could come from the content that is removed or from the exact repeats. We separate the two with a third clip that keeps the blocks of freezing but fills each extra slot with the next frame of the video instead of a copy, so that it shows nearly the same content without exact repeats (Appendix~\ref{app:trn-freeze}). It is as accurate as the frozen clip, and the two clips agree more closely than the normal clip agrees with itself when every frame is moved by one frame of the video. So TRN's loss under freezing comes from the removed content, with only a small extra effect of the exact repeats.
\end{itemize}
With a quarter of the frames removed by its operator, R3D-50, R3D-18, MC3-18, V-JEPA2 and TRN keep 100\%, 99\%, 100\%, 99\% and 94\% of their accuracy on the full clip, and with half of the frames removed 98\%, 97\%, 99\%, 95\% and 88\% (Appendix~\ref{app:models}).
Occlusion replaces a frame with a flat frame of one average colour, and Integrated Gradients integrates from a clip made only of such flat frames.
The TRN checkpoints released with Play Fair~\citep{will_price_ec92d5a0} are no longer available, so we use the official TRN release instead.

\section{Adding copies}
\label{app:adding}

Targets are chosen by the model's importance $I$: one among the two most important contents, and a second from the middle ranks when available, both with $I > 0.01$.
Copies are exact, or have Gaussian noise added ($\sigma = 2/255$) to check that the results do not depend on pixel-identical frames.
How the copies are added depends on which inputs the model handles correctly (Section~\ref{sec:removal}).

\paragraph{Insertion.}
MC3-18 and V-JEPA2 use insertion, with $m \in \{3, 5, 9\}$.
The reference clip is the model's own 16 frames, each shown once ($m_{\mathrm{ref}} = 1$).
The target clip inserts $m - 1$ copies of $t$ next to it, so it has $15 + m$ frames.
Besides repeating $t$, this changes one other thing: the clip becomes longer.
The control clip has the same length as the target clip, but does not repeat $t$.
Instead, it adds one copy to each of $m - 1$ other contents.
Each of these contents is then shown twice instead of once, so no single content fills much more of the clip than in the reference clip.
Because of this, the control clip never shows one content $m$ times in a row.
So it does not test whether a long run of copies of any content changes the model's output.
The length check of Appendix~\ref{app:operator} covers this case: on these two models, repeated frames as such do not change the accuracy.

\paragraph{Reallocation.}
R3D-50, R3D-18 and TRN use reallocation, which keeps the length fixed, with $m \in \{4, 6, 8\}$ on R3D-50 and R3D-18, and $m = 4$ on TRN, which has only 8 slots.
The reference clip takes every other frame of the model's input and shows each twice ($m_{\mathrm{ref}} = 2$), which makes room for repetition: the target clip gives $t$ more slots by reducing some other contents to one copy, so every content is still shown.
The control clip reduces the same contents to one copy, and gives the freed slots to the content with the smallest importance $|I|$.
Reallocation requires that the model treats a clip in which every frame is shown twice like the original clip: the reference clip keeps the original prediction for 94.1\% (R3D-50), 95.7\% (R3D-18) and 87.8\% (TRN) of videos.
In this design, a video is kept if the model classifies its reference clip correctly, because the reference clip is the clip whose attributions we compare.
Of the kept videos, 207 of 220 (R3D-50), 330 of 345 (R3D-18) and 215 of 245 (TRN) are also classified correctly from the model's normal input.

\paragraph{Copies and the removal operator.}
Under deletion, keeping either of two neighbouring exact copies, with the same other frames, gives the same clip, so the two are exactly interchangeable ($\varepsilon = 0$ in Proposition~\ref{prop:split}); under freezing, the removed copy is filled from neighbours that depend on which copy is removed, so in general $\varepsilon > 0$.
Freezing can also leave the input unchanged: if both neighbours of a removed copy show the same content, both filled clips equal the original clip, and the leave-one-out score of that copy is exactly zero, whatever the model computes (Appendix~\ref{app:loo-freeze}).
We therefore also compute leave-one-out with deletion on R3D-50 and R3D-18, where removing one frame shortens the clip only from 16 to 15 frames and changes accuracy by 2.4 and 2.2 points; on TRN this check is not possible.

\paragraph{The gate.}
We compare attributions for the same predicted class, so a target clip and its control clip enter the results only if the model predicts the same class on both of them as on the reference clip.
Table~\ref{tab:e1-data} gives the share of pairs that pass.
On TRN, which has a single value of $m$, the dilution slope comes from one point.

\section{The model's change in E1}
\label{app:e1-model}

Table~\ref{tab:e1-rI} gives the model's change in dependence on the target, $r_I$, at each number of copies.
MC3-18's dependence on the target grows with the target's share of the clip; consistent with this, its output barely changes when every frame is repeated, so that no frame's share changes (Appendix~\ref{app:whole-repeat}).
Figure~\ref{fig:bias-map} and the tables report different medians.
For Figure~\ref{fig:bias-map}, we first divide each target's $r_\phi$ by its own $r_I$, and then take the median of these ratios over the targets; the figure also leaves out targets with $r_I \le 0$.
The tables, such as Table~\ref{tab:e1-loo}, instead give the median of $r_\phi$ and the median of $r_I$, each taken over the targets on its own.
Dividing one of these medians by the other therefore does not in general give the value in Figure~\ref{fig:bias-map}.
For example, for leave-one-out on MC3-18, Table~\ref{tab:e1-loo} gives a median $r_\phi$ of 0.13 and a median $r_I$ of 3.22, whose ratio is 0.040, while Figure~\ref{fig:bias-map} shows 0.046.

\begin{table}[pos=h]
\centering
\caption{The model's own change $r_I$ at each number of copies, in the target clips and in the control clips. Medians over the pairs that pass the gate.}
\label{tab:e1-rI}
\begin{tabular}{lccc}
\toprule
model & copies & target clip & control clip \\
\midrule
R3D-50  & $\times 2, 3, 4$ & 0.95, 1.18, 1.28 & 0.80, 0.64, 0.71 \\
R3D-18  & $\times 2, 3, 4$ & 1.06, 1.16, 1.30 & 0.94, 0.92, 0.78 \\
MC3-18  & $\times 3, 5, 9$ & 2.00, 2.58, 3.22 & 0.90, 0.83, 0.70 \\
V-JEPA2 & $\times 3, 5, 9$ & 0.96, 0.95, 0.87 & 0.77, 0.54, 0.84 \\
TRN     & $\times 2$       & 1.32             & 0.98 \\
\bottomrule
\end{tabular}
\end{table}

\section{Leave-one-out under controlled repetition}
\label{app:e1-loo}

Leave-one-out depends on the removal operator, and with freezing part of its result is fixed by the operator alone (Appendix~\ref{app:loo-freeze}).
We therefore report it with deletion wherever the model allows it: on MC3-18 and V-JEPA2, which use deletion throughout, and on R3D-50 and R3D-18, where removing a single frame shortens the clip only from 16 to 15 frames and changes their accuracy by only 2.4 and 2.2 points (Appendix~\ref{app:length}).
TRN accepts only 8 frames, so for TRN we can only report leave-one-out with freezing.
Table~\ref{tab:e1-loo} gives both operators for the R3D models, to show how much the operator matters.

\begin{table}[pos=h]
\centering
\caption{Leave-one-out under controlled repetition, at the largest number of copies tested. ``Copies'' is the number of copies of the target relative to the reference clip. $r_I$ is the model's own change in dependence on the target. Score per copy: the per-copy ratio $r_\phi$, that is, the mean leave-one-out score of one copy of the target in the target clip (or in the control clip), divided by the mean score of one copy of the target in the reference clip. $\beta$: dilution slope with 95\% bootstrap interval ($\beta = -1$ is an even split among the copies). Medians over targets. Exact copies. Freezing rows for TRN, and for R3D-50 and R3D-18 for comparison, are marked $^\dagger$: their scores are partly fixed by the operator.}
\label{tab:e1-loo}
\begin{tabular}{llccccc}
\toprule
 & & & & \multicolumn{2}{c}{score per copy} & \\
\cmidrule(lr){5-6}
model & removal & copies & $r_I$ & target & control & $\beta$, target (control) \\
\midrule
R3D-50  & deletion & $\times 4$ & 1.28 & 0.01 & 0.64 & $-0.27$ $[-0.72, -0.15]$ ($+0.17$) \\
R3D-18  & deletion & $\times 4$ & 1.30 & 0.36 & 0.56 & $\phantom{-}0.00$ $[-0.26, \phantom{-}0.17]$ ($+0.13$) \\
MC3-18  & deletion & $\times 9$ & 3.22 & 0.13 & 0.70 & $-0.77$ $[-0.84, -0.70]$ ($-0.14$) \\
V-JEPA2 & deletion & $\times 9$ & 0.87 & 0.30 & 0.83 & $-0.48$ $[-0.69, -0.22]$ ($-0.05$) \\
\midrule
TRN     & freezing$^\dagger$ & $\times 2$ & 1.32 & 0.02 & 1.03 & $-2.60$ $[-3.19, -2.25]$ ($+0.25$) \\
R3D-50  & freezing$^\dagger$ & $\times 4$ & 1.28 & $-0.05$ & 0.39 & $-1.38$ $[-1.91, -1.07]$ ($-0.11$) \\
R3D-18  & freezing$^\dagger$ & $\times 4$ & 1.30 & $-0.02$ & 0.62 & $-1.55$ $[-1.69, -1.38]$ ($-0.09$) \\
\bottomrule
\end{tabular}
\end{table}

\paragraph{With deletion, leave-one-out dilutes on every model where it can be tested.}
On all four models, the score of one copy of the target falls well below its value in the control clip, and well below the model's own change in dependence on the target ($r_I$ between 0.87 and 3.22).
How far it falls depends on the model.
On R3D-50, each copy keeps almost none of its score (0.01).
On MC3-18, it keeps 0.13, although the model's dependence on the target more than triples.
On V-JEPA2 and R3D-18, it keeps 0.30 and 0.36.
On R3D-18, 0.36 is close to an even split of the model's dependence among four times as many copies ($1.30 / 4 = 0.33$).
The dilution slope of the target lies clearly below that of its control on MC3-18 and V-JEPA2, where the two intervals do not overlap.
On R3D-50 it is also below, but the interval of the control ($[-0.18, +0.43]$) overlaps that of the target slightly.
On R3D-18, the two intervals overlap on the 120 videos used for the comparison with freezing; on all 345 videos with E1 clips, the slope is $-0.19$ $[-0.31, -0.08]$ for the target and $+0.08$ $[+0.02, +0.18]$ for the control, with 0.44 per copy.

\paragraph{With freezing, the score per copy is close to zero on every model, but this is partly fixed by the operator.}
On R3D-50, deletion gives a similar result (0.01 against $-0.05$ per copy), so there the near-zero score does not come from the operator.
On R3D-18, it does: deletion gives 0.36 per copy and a slope of 0.00, against $-0.02$ and $-1.55$ with freezing.
On TRN, we cannot separate the two: TRN accepts exactly 8 frames, so a frame cannot be deleted, and freezing is the only removal operator we can use.
Its result is consistent with dilution, but part of it may come from the operator, as on R3D-18.

\section{Inversions under controlled repetition}
\label{app:e1-inv}

Table~\ref{tab:e1-inv} gives the \emph{share of inversions} (Section~\ref{sec:readouts}) in the target clips and in the control clips: for each target, the fraction of the contents that can invert (ranked below the target in the reference clip, and still less important to the model) that the attribution method ranks above the target, averaged over targets and seeds.
A content counts as ranked below the target in the reference clip when its score is lower than the target's by more than a margin, set separately for each reference clip.
Here, in every clip, a content's score is the largest score among the frames that show it: one frame in the reference clip of insertion, two in the reference clip of reallocation, and $m$ for the target in the target clip.
For Shapley values, we estimate the scores of the reference clip twice, with two random seeds, and take for each content the absolute difference between its two estimates; the margin is twice the median of these differences over the contents of the clip.
For the attribution methods run once, the margin is 5\% of the range of the contents' scores in the reference clip, that is, of the largest score minus the smallest.
On MC3-18, the share of inversions for Shapley values is lower in the target clips than in the control clips, because the model's dependence on the target more than triples, so the target keeps its lead despite the dilution.
Grad-CAM's inversions on MC3-18 match its low ratio in Figure~\ref{fig:bias-map}: the model's dependence on the target triples, while Grad-CAM's per-copy ratio $r_\phi$ falls only to 0.54, so contents that the model depends on less can still overtake it.
The scores of the copies fall for occlusion and Integrated Gradients, but in these clips this does not lead to more inversions.

\begin{table}[pos=h]
\centering
\caption{Inversions under controlled repetition: the share of contents that the attribution method ranked clearly below the target in the reference clip, that the model still depends on less than on the target, and that the attribution method ranks above the target after repetition. Target clip / control clip, largest number of copies tested, exact copies. Bold: the target clip has more inversions than the control clip beyond sampling noise, that is, the 95\% bootstrap interval of the difference (target minus control), from 2,000 resamples of the videos, lies entirely above zero. Leave-one-out uses deletion except on TRN ($^\dagger$, freezing); R3D-18 with deletion uses 120 videos.}
\label{tab:e1-inv}
\begin{tabular}{lccccc}
\toprule
attribution method & R3D-50 & R3D-18 & MC3-18 & V-JEPA2 & TRN \\
\midrule
Shapley values       & 0.16 / 0.12 & \textbf{0.23 / 0.09} & 0.01 / 0.06 & 0.19 / 0.18 & \textbf{0.36 / 0.08} \\
Leave-one-out        & \textbf{0.49 / 0.26} & \textbf{0.50 / 0.37} & \textbf{0.12 / 0.00} & 0.21 / 0.14 & \textbf{0.39 / 0.17}$^\dagger$ \\
Occlusion            & 0.16 / 0.25 & 0.16 / 0.23 & 0.07 / 0.07 & 0.15 / 0.22 & 0.17 / 0.15 \\
Integrated Gradients & 0.12 / 0.29 & 0.22 / 0.17 & 0.01 / 0.14 & 0.12 / 0.67 & 0.09 / 0.10 \\
Grad-CAM             & 0.20 / 0.28 & \textbf{0.33 / 0.25} & \textbf{0.18 / 0.06} & 0.06 / 0.21 & \textbf{0.15 / 0.06} \\
\bottomrule
\end{tabular}
\end{table}

\section{Natural videos: data and procedures}
\label{app:natural}

\paragraph{Data.}
E2 and E3 use four of the five models: MC3-18, R3D-18 and R3D-50 on 169, 159 and 158 UCF101 test videos, and V-JEPA2 on 68 SSv2 test videos, sampled evenly across classes from 200 (100 on SSv2) and keeping those the model classifies correctly.
Each clip is the model's own input, with the frame sampling, removal operator and empty-clip value of E1.
Shapley values are estimated from 64 random orderings of the frames (32 on V-JEPA2), with two random seeds.
To find runs of similar frames, we embed each frame with DINOv2 and cluster the frames with Ward linkage~\citep{ward1963hierarchical}, allowing only neighbouring clusters to merge; we use the agglomerative clustering of scikit-learn~\citep{pedregosa2011scikit}, which also gives the average-linkage tree of Section~\ref{sec:finding-groups}.
This gives a tree whose every cut splits the clip into runs of consecutive frames, from 16 single frames up to the whole clip.

\paragraph{E2.}
Removing any single frame barely changes the output: even the most important single frame accounts for only 0.02--0.06 of the clip's total contribution $I(N)$.
Added up over all frames, the single-frame importances give $-0.04$ (MC3-18), $-0.07$ (R3D-18), $0.00$ (R3D-50) and $0.02$ (V-JEPA2) of $I(N)$, so removing one frame at a time misses almost all of the clip's contribution.
We compute redundancy only for groups that matter to the model, with $I(G) > 0.02$ (Table~\ref{tab:e2-redundancy}).
Section~\ref{sec:e2} shows that the summed occlusion score of a group, divided by the group's importance, falls as the group's redundancy grows.
On MC3-18 this ratio stays above 2, because there the response to the flat frame makes every occlusion score larger (Appendix~\ref{app:flat-frame}), but it still falls as redundancy grows.
The same ratio for leave-one-out also falls, but this is partly built in: redundancy is computed from the same single-frame removals that leave-one-out uses.

\paragraph{E3.}
Each clip is cut into $k$ segments, runs of consecutive similar frames, by stopping the merges of the DINOv2 tree when $k$ clusters are left (Section~\ref{sec:natural}); we use $k = 4$ and, separately, $k = 8$.
We use a pair of segments $(A, B)$ only when $A$ clearly matters more: its group value is above 0.02, and more than 0.02 above that of $B$.
Two segments count as being of about equal size when neither has more than twice as many frames as the other.
To find the chance level, we shift each video's frame scores along the clip by every offset from 1 frame to one less than the number of frames in the clip, with the scores that pass the last frame wrapping around to the first, and for each pair of segments take the share of these shifts that give an inversion; this keeps how smoothly the scores change from frame to frame, but breaks their link to the segments.
The gain of an attribution method is the chance level minus its inversion rate.
We then subtract the gain on pairs of about equal size from the gain on pairs in which $A$ is at least twice as long as $B$.
A negative difference means that the attribution method orders the two parts worse when the more important part is the longer one; its 95\% interval comes from resampling videos.
Table~\ref{tab:e3} gives every model and both values of $k$; beyond the cases in Section~\ref{sec:e3}, it shows R3D-18 with $k = 4$, where the inversion rates are 0.29 against 0.19 (difference in gain $-0.12$), and R3D-50 with $k = 4$, where the difference in gain is $-0.05$ $[-0.15, +0.06]$ and its interval includes zero.
A second run of Shapley values, with a different random seed, gives differences in gain between $-0.20$ and $-0.09$ on V-JEPA2, R3D-50 and R3D-18, so the result does not depend on the seed.
For the other attribution methods, the interval excludes zero only in some cases: occlusion on V-JEPA2 (both $k$) and on MC3-18 ($k = 8$), leave-one-out on R3D-18 (both $k$), Integrated Gradients on R3D-18 ($k = 4$), and Grad-CAM on R3D-18 ($k = 4$) and on MC3-18 ($k = 8$) (Table~\ref{tab:e3-other}).

\paragraph{E4, denser sampling.}
E4 splits the model's 16 frames into four fixed segments of four consecutive frames, not into the DINOv2 segments of E2 and E3.
To \emph{densify} a segment by a factor $d$, we replace its 4 frames with $4d$ frames sampled evenly over the same stretch of the video, so that $d = 2$ gives 8 frames and $d = 3$ gives 12.
The target is the segment with the largest group value, and we use it only if that value is above 0.01.
We leave out clips whose prediction changes when a segment is densified: 6 of 196 on MC3-18 and 3 of 116 on V-JEPA2.
As in E1, the model's change $r_I$ is the change in the importance of the target segment, and an attribution method's change $r_\phi$ is the change in the mean score of the segment's frames.
An inversion is another segment that the model depends on less than on the target, by group value, but that gets a higher mean score.
For Shapley values on V-JEPA2 at $d = 3$, the share of such segments rises from 0.26 in the original clip to 0.41 when the target segment is densified, and falls to 0.12 when the control segment is densified instead.
Some SSv2 videos are too short to supply $4d$ distinct frames for the segment, so some frames repeat: this happens in 47 of V-JEPA2's 116 densified clips, mostly at $d = 3$, while at $d = 2$, 25 of the 29 target clips use only distinct frames.
On MC3-18, the target segment's frames lose score even when the control segment is densified, because the whole clip becomes longer: the dilution slope is $-0.44$ when the target segment is densified and $-0.20$ when the control segment is, so the part caused by densifying the target itself is about $-0.24$.
MC3-18's four segments also have almost the same group value: the most important one leads the next by only about 7\% of its value.

Table~\ref{tab:fr-methods} gives every attribution method in E4, with the dilution slope $\beta$ both when the target segment gets the extra frames (target clip) and when the least important segment gets them (control clip).
If giving the target segment more frames causes the fall, the slope is more negative in the target clip than in the control clip.
This is clear for Shapley values on both models, for occlusion on V-JEPA2 and for leave-one-out on MC3-18.
For Grad-CAM on both models and Integrated Gradients on MC3-18, most of the fall also appears in the control clip, as in E1 (Section~\ref{sec:e1-model}).
Leave-one-out on V-JEPA2 rests on 19 videos, and its interval includes zero.
Integrated Gradients was not run on V-JEPA2, because its scores do not add up there (Appendix~\ref{app:ig-steps}).

\begin{table}[pos=h]
\centering
\caption{E4 for every attribution method. $r_\phi$: mean score of one frame of the target segment, relative to the original clip, at $d = 2$ / $d = 3$ (medians over videos). $\beta$: slope of $\log r_\phi$ against $\log d$ for the target segment's frames, when the target segment gets the extra frames (target clip) and when the least important segment gets them (control clip), with 95\% intervals for the target clip. Only videos with a positive score in the original clip enter each row: 18--29 videos on V-JEPA2 and 30--48 on MC3-18. Leave-one-out uses deletion. --: not run.}
\label{tab:fr-methods}
\small
\resizebox{\textwidth}{!}{%
\begin{tabular}{lcccccc}
\toprule
 & \multicolumn{3}{c}{V-JEPA2} & \multicolumn{3}{c}{MC3-18} \\
\cmidrule(lr){2-4}\cmidrule(lr){5-7}
 & $r_\phi$ & $\beta$, target clip & $\beta$, control clip & $r_\phi$ & $\beta$, target clip & $\beta$, control clip \\
\midrule
model ($r_I$)        & 0.96 / 0.94 & $-0.01$ $[-0.08, +0.10]$ & $+0.02$ & 0.90 / 0.90 & $+0.32$ $[+0.03, +0.54]$ & $+0.03$ \\
Shapley values       & 0.67 / 0.49 & $-0.50$ $[-0.84, -0.29]$ & $+0.06$ & 0.73 / 0.62 & $-0.44$ $[-0.54, -0.36]$ & $-0.20$ \\
Leave-one-out        & 0.42 / 0.51 & $-0.70$ $[-1.57, +0.11]$ & $+0.00$ & 0.31 / 0.05 & $-1.30$ $[-1.63, -0.54]$ & $+0.29$ \\
Occlusion            & 0.04 / 0.04 & $-0.95$ $[-2.10, -0.56]$ & $+0.04$ & 0.63 / 0.54 & $-0.61$ $[-0.73, -0.43]$ & $-0.23$ \\
Integrated Gradients & --          & --                       & --      & 0.76 / 0.62 & $-0.42$ $[-0.47, -0.38]$ & $-0.36$ \\
Grad-CAM             & 0.80 / 0.69 & $-0.34$ $[-0.50, -0.08]$ & $-0.23$ & 0.73 / 0.58 & $-0.47$ $[-0.55, -0.40]$ & $-0.37$ \\
\bottomrule
\end{tabular}}
\end{table}

\section{Grouping the other attribution methods}
\label{app:other-groups}

Each of the attribution methods in Section~\ref{sec:why} can assign a score to a group of frames $G \subseteq N$, but grouping means something different for each of them, and it removes dilution only for Shapley values.
Play Fair computes the same quantity as Shapley values, so it can be grouped in the same way.

\paragraph{Leave-one-out.}
Removing a whole group from the full clip gives the score $v(N) - v(N \setminus G)$, which is the importance $I(G)$ (Equation~\ref{eq:importance}).
If all frames that show a content lie in the same group, this score is not diluted.
But it is the quantity we use as the reference for the model's own dependence, so it cannot be evaluated against that reference.
It also does not decompose the output: the scores of the groups need not add up to $v(N) - v(\emptyset)$.
If frames that show the same content are split across two groups, removing one group leaves the other, and both scores are again close to zero.

\paragraph{Occlusion.}
Replacing every frame of a group with a flat frame is possible.
It differs from $I(G)$ only by the model's response to the inserted flat frames, which on our models is often as large as the importance itself (Appendix~\ref{app:flat-frame}).

\paragraph{Integrated Gradients and Grad-CAM.}
For these attribution methods, the natural score of a group is the sum of the scores of its frames.
For Integrated Gradients this is exact, because the scores of all input elements add up by completeness.
So grouping adds nothing to the frame-level scores: the score of a group of copies is the sum of the scores of the copies.
This sum grows with the number of copies whenever each copy keeps its score, so it does not follow the model's dependence on the content either.

When each frame displays the score of its group, the score of a part of the video is the score of its group, not the sum of the scores displayed on its frames: adding up the displayed scores would multiply the group's score by its number of frames.

\section{Group attribution: details}
\label{app:groups-details}

\paragraph{The groupings.}
Each frame is embedded with DINOv2 (the small model, its class token), and frames are clustered by the Euclidean distance between their normalised embeddings, with only neighbouring clusters allowed to merge, so that every group is a run of consecutive frames.
The threshold $\tau$ is calibrated on the E2/E3 videos for the 16-frame models and on 150 other SSv2 videos for TRN, for a median of 8 groups for 16 frames and 4 for TRN.
On MC3-18, E4 allowed up to 12 groups.
Exact group Shapley values over more groups were too expensive on our larger models.
Group values use the predicted class, removal operator and empty-clip value of E1.
Figure~\ref{fig:groups} uses 60 videos for R3D-50, R3D-18 and MC3-18, 245 for TRN and 34 for V-JEPA2 in E1, and in E4 48 of the 49 MC3-18 videos of Section~\ref{sec:framerate} and 29 for V-JEPA2.
On R3D-50, R3D-18 and TRN the clip length is fixed, so windows of a fixed width are the same as a fixed number of 4 windows.

\paragraph{Groups that know the contents.}
On the E1 clips, with all copies of each content in one group, the dilution slopes of the group value lie between $+0.04$ and $+0.17$ at the largest number of copies.
On V-JEPA2, where exact values over 16 contents are too expensive, the target's copies form one group and the other contents are joined into neighbouring pairs.
DINOv2, cut to the same number of groups, puts the target's copies in a group of their own in 86--100\% of clips, and on the four models where both were computed it then gives the same values.
These runs use 60 videos for R3D-50, R3D-18 and MC3-18.

\paragraph{Groups that do not know the contents.}
Table~\ref{tab:groups-e1} and Table~\ref{tab:groups-fr} give the scores per copy and per frame without dividing by $r_I$.
On R3D-50 and R3D-18, $r_I$ of the targets with $r_I > 0$ is 1.82 and 1.47 at four times the copies, which is why the average-linkage scores, which stay at about 1, keep only 0.54 and 0.68 of it.
On R3D-18, 8 DINOv2 groups give one copy 1.07 of its reference score, and 8 windows give it 0.58.
Windows of a fixed width dilute most when the clip gets longer: on V-JEPA2, the denser segment covers more windows, and each of its frames keeps 0.37 of its base score.
A fixed number of DINOv2 groups keeps 0.97--1.12 per copy in E1 on four models, but 0.72 on V-JEPA2, and 0.79--0.89 per frame in E4 on V-JEPA2, where the extra frames must be split across the fixed number of groups.
The Ward threshold gives 0.96--1.23 per copy in E1 on four models and 0.73 on V-JEPA2, and 0.63 (V-JEPA2) and 0.77 (MC3-18) per frame in E4.
Part of the drop on V-JEPA2 in E1 comes from group membership: the target's group in the reference clip can contain neighbouring frames that its group in the target clip does not.

\paragraph{Rankings, resolution and cost.}
In E4 on V-JEPA2 at $d = 3$, the inversions of the average-linkage grouping are 0.23 $[0.11, 0.37]$, the same as when the control segment is densified (0.26), while those of windows rise to 0.38--0.42.
On MC3-18, where the model's dependence on the target triples, inversions are rare for every attribution method (0.02--0.08), and frame-level Shapley values have the fewest.
In 10\% of clips, the average-linkage grouping merges the clip into only 2 or 3 groups.
Embedding the frames with DINOv2 adds one pass over the 16 frames.

\section{Deletion and insertion curves}
\label{app:curves}

\paragraph{Procedure.}
We use the clips of E2 and E3, with the removal operator and empty-clip value of E1.
A deletion curve starts from the full clip and removes frames in the order of a ranking, highest first, until no frame is left.
An insertion curve starts from the empty clip and adds frames back in the same order.
After each step we record the probability $P$ of the predicted class and rescale it as $(P - 1/K)/(P_{\text{full}} - 1/K)$, so that the full clip has 1 and the empty clip has 0.
The rescaled value can exceed 1 when a partial clip gives a higher probability than the full clip.
The area under a curve is the mean of its points.
A lower deletion area and a higher insertion area are better.
We keep the clips with $P_{\text{full}} - 1/K \ge 0.05$: 169, 159, 158 and 68 clips on MC3-18, R3D-18, R3D-50 and V-JEPA2.
Intervals are 95\% bootstrap intervals over videos, and differences between two rankings are paired by clip.

\paragraph{Whole groups.}
Each clip is split into the average-linkage groups of Section~\ref{sec:finding-groups}, and every curve removes or adds back one whole group per step.
Only the order of the groups changes between rankings.
We order them by their group Shapley value, by the mean or the sum of the frame scores in the group for each of the five frame-level attribution methods (Shapley values, leave-one-out, occlusion, Integrated Gradients and Grad-CAM), or at random.
Table~\ref{tab:curves-groups} gives the areas when each step counts as one point.
The group Shapley values give the lowest deletion area and the highest insertion area on all four models, and their margin over each of the other eleven rankings has an interval that excludes zero.
Their closest competitor is the mean or the sum of the frame-level Shapley values, or, for insertion on MC3-18, the sum of the leave-one-out scores.
Rankings by Integrated Gradients and Grad-CAM are the furthest behind, and are sometimes close to random.

We also compute the areas with one point per removed frame, so that a group of three frames counts as three steps.
This readout favours rankings that put small groups with high scores first, which the mean ranking does, while the group Shapley value ranks a group by its whole contribution, whatever its size.
In this readout, the group Shapley values still give the lowest deletion area on all four models, but the gap is significant only on R3D-50.
For insertion, they are significantly worse than the mean of the frame-level Shapley values on R3D-18 ($-0.05$ $[-0.09, -0.01]$) and R3D-50 ($-0.07$ $[-0.11, -0.04]$).

On the E4 clips of MC3-18 and V-JEPA2, we ran whole-group curves with the Shapley rankings only (group value, mean, sum and random), for the base clip and for the clip with the target segment at $d = 3$.
With one point per group, the group values give the lowest deletion area and the highest insertion area in all eight comparisons.
Against the closest ranking, the interval excludes zero in six of them, and touches zero in the other two (deletion on the MC3-18 base clip and insertion on the V-JEPA2 base clip).

\begin{table}[pos=t]
\centering
\small
\caption{Whole-group deletion and insertion areas on the clips of E2 and E3, one point per group. ``Closest'' is the best of the eleven rankings other than group Shapley values; ``Margin'' is group Shapley minus closest, with its 95\% interval.}
\label{tab:curves-groups}
\begin{tabular}{lccllc}
\toprule
Model & Group Shapley & Closest & (ranking) & Margin & Random \\
\midrule
\multicolumn{6}{l}{\emph{Deletion area (lower is better)}} \\
MC3-18  & 0.698 & 0.715 & mean Shapley & $-0.017$ $[-0.024, -0.010]$ & 0.858 \\
R3D-18  & 0.604 & 0.630 & sum Shapley  & $-0.026$ $[-0.035, -0.018]$ & 0.763 \\
R3D-50  & 0.662 & 0.696 & mean Shapley & $-0.034$ $[-0.044, -0.025]$ & 0.781 \\
V-JEPA2 & 0.387 & 0.428 & sum Shapley  & $-0.040$ $[-0.057, -0.025]$ & 0.623 \\
\midrule
\multicolumn{6}{l}{\emph{Insertion area (higher is better)}} \\
MC3-18  & 1.005 & 0.990 & sum leave-one-out & $+0.014$ $[+0.007, +0.024]$ & 0.861 \\
R3D-18  & 0.931 & 0.905 & sum Shapley  & $+0.026$ $[+0.013, +0.042]$ & 0.771 \\
R3D-50  & 0.880 & 0.861 & sum Shapley  & $+0.019$ $[+0.010, +0.029]$ & 0.794 \\
V-JEPA2 & 0.787 & 0.765 & sum Shapley  & $+0.022$ $[+0.006, +0.040]$ & 0.605 \\
\bottomrule
\end{tabular}
\end{table}

\paragraph{Single frames.}
Here every step removes or adds back one frame, ordered by its score, with ties broken at random.
Table~\ref{tab:curves-frames} compares frame-level Shapley values with the broadcast scores of the average-linkage grouping and of 8 windows.
Of these four orderings, frame-level Shapley values give the highest insertion area on all four models.
For deletion, 8 windows are as good as frame-level Shapley values on MC3-18, R3D-18 and R3D-50, and better on V-JEPA2.
The broadcast scores of the average-linkage grouping are behind by 0.04--0.11 for insertion, and by 0.02--0.06 for deletion on MC3-18, R3D-18 and R3D-50; on V-JEPA2 the deletion difference is not significant.
So broadcast scores order single frames slightly worse than frame-level Shapley values do, partly because all frames of a group share one score.

\begin{table}[pos=t]
\centering
\small
\caption{Single-frame deletion and insertion areas on the clips of E2 and E3, one frame per step.}
\label{tab:curves-frames}
\begin{tabular}{lcccccccc}
\toprule
& \multicolumn{4}{c}{Deletion (lower is better)} & \multicolumn{4}{c}{Insertion (higher is better)} \\
\cmidrule(lr){2-5} \cmidrule(lr){6-9}
Model & Shapley & Avg.\ link. & 8 windows & Random & Shapley & Avg.\ link. & 8 windows & Random \\
\midrule
MC3-18  & 0.815 & 0.868 & 0.825 & 1.018 & 1.182 & 1.125 & 1.171 & 1.031 \\
R3D-18  & 0.719 & 0.776 & 0.730 & 0.927 & 1.134 & 1.023 & 1.080 & 0.916 \\
R3D-50  & 0.795 & 0.819 & 0.796 & 0.931 & 1.018 & 0.977 & 1.006 & 0.922 \\
V-JEPA2 & 0.485 & 0.500 & 0.440 & 0.693 & 0.863 & 0.759 & 0.850 & 0.711 \\
\bottomrule
\end{tabular}
\end{table}

\section{Proof of Proposition~\ref{prop:split}}
\label{app:proofs}

Write $w(s) = s!\,(n - s - 1)!/n!$ for the weight that the Shapley value gives to a subset of size $s$.
Assume $n \ge 2$.

\paragraph{Step 1: pair the subsets.}
The Shapley value $\phi_i$ sums over all subsets of the other frames, $N \setminus \{i\}$.
Each of these subsets either does not contain $j$, in which case it is some $S \subseteq N \setminus \{i, j\}$, or contains $j$, in which case it is $S \cup \{j\}$ for some $S \subseteq N \setminus \{i, j\}$.
Grouping the two terms that share the same $S$ gives
\begin{equation*}
  \phi_i = \sum_{S \subseteq N \setminus \{i, j\}}
  \Bigl( w(|S|)\,[v(S \cup \{i\}) - v(S)] + w(|S| + 1)\,[v(S \cup \{i, j\}) - v(S \cup \{j\})] \Bigr).
\end{equation*}
Exchanging the roles of $i$ and $j$ gives the same expression for $\phi_j$, with $v(S \cup \{j\})$ in the first bracket and $v(S \cup \{i\})$ subtracted in the second.

\paragraph{Step 2: subtract.}
The terms $v(S)$ and $v(S \cup \{i, j\})$ cancel, and
\begin{equation*}
  \phi_i - \phi_j = \sum_{S \subseteq N \setminus \{i, j\}} \bigl( w(|S|) + w(|S| + 1) \bigr)\,
  \bigl[ v(S \cup \{i\}) - v(S \cup \{j\}) \bigr].
\end{equation*}

\paragraph{Step 3: the weights sum to one.}
There are $\binom{n-2}{s}$ subsets $S$ of size $s$, and
\begin{equation*}
  \binom{n-2}{s} w(s) = \frac{n - s - 1}{n(n-1)}, \qquad
  \binom{n-2}{s} w(s + 1) = \frac{s + 1}{n(n-1)} .
\end{equation*}
Their sum is $1/(n-1)$ for every $s$, so the total weight over $s = 0, \dots, n-2$ is $1$.
The weights are non-negative, so $\phi_i - \phi_j$ is a weighted average of the differences $v(S \cup \{i\}) - v(S \cup \{j\})$.
Each difference lies in $[-\varepsilon, \varepsilon]$, hence $|\phi_i - \phi_j| \le \varepsilon$.

\paragraph{Step 4: the content.}
For $i \in C$,
\begin{equation*}
  \phi_i - \frac{\Phi_C}{m} = \frac{1}{m} \sum_{j \in C} (\phi_i - \phi_j).
\end{equation*}
The term $j = i$ is zero, and each of the other $m - 1$ terms has absolute value at most $\varepsilon$ by Step 3.
So $|\phi_i - \Phi_C / m| \le (m - 1)\,\varepsilon / m$.
With $\varepsilon = 0$, this gives $\phi_i = \Phi_C / m$. \hfill $\square$

\section{Play Fair and Shapley values with deletion}
\label{app:playfair}

We ran the authors' Play Fair code on the E1 clips of two models, with the same value function as our Shapley values with deletion (Shapley-drop).
As a measure of sampling noise alone, we compare two runs of Shapley-drop with different random seeds.

\begin{table}[pos=h]
\centering
\caption{Play Fair against Shapley values with deletion (Shapley-drop) on the E1 clips. Correlations are between the frame scores of each clip (median over clips). The last row is the share of clips.}
\label{tab:playfair}
\begin{tabular}{lcc}
\toprule
 & R3D-50 (27 targets) & MC3-18 (32 targets) \\
\midrule
correlation, Play Fair vs.\ Shapley-drop seed 0 & 0.79 & 0.84 \\
correlation, Shapley-drop seed 1 vs.\ seed 0 & 0.65 & 0.78 \\
Play Fair closer to seed 0 than seed 1 is & 91\% & 88\% \\
\bottomrule
\end{tabular}
\end{table}

Play Fair and Shapley-drop both estimate the same Shapley values from a sample of subsets, so each has sampling noise, and more model evaluations give less noise.
Two runs of Shapley-drop each carry the noise of one run.
Play Fair used 3.7--3.8 times as many model evaluations per clip (a median of 4,254 against 1,115 on MC3-18, and 3,090 against 831 on R3D-50, on the same clips), so its own noise is smaller.
This is why Play Fair agrees with Shapley-drop more closely than two runs of Shapley-drop agree with each other, as expected if the two estimate the same quantity.
For every target, we also compared the per-copy ratio $r_\phi$ and the dilution slope $\beta$ between Play Fair and Shapley-drop.
All 95\% intervals of the differences include zero, and the differences are about as large as those between the two seeds of Shapley-drop.
On MC3-18, with nine copies, Play Fair keeps 0.13 of the model's change ($r_\phi / r_I$, median over 27 targets), against 0.12 for Shapley-drop on the same targets.
MC3-18 is the more informative of the two models, because its output hardly depends on clip length, so deleting frames is valid there (Appendix~\ref{app:length}).
On R3D-50, both attribution methods mix the effect of content with the effect of length, but they still agree with each other.

\section{A yardstick that averages over subsets}
\label{app:reference}

Importance $I(C)$ measures the drop in output when the content is removed from the full clip only (Section~\ref{sec:problem}).
To check that our conclusions do not depend on this choice, we repeat the comparison with a reference that averages over all subsets of the other frames: the group Shapley value $\Psi_C$ of the content, computed with all frames of the content as one player (Section~\ref{sec:groups}).
Its change is $r_\Psi = \Psi'_{C'} / \Psi_C$.
We use the E1 clips on which group values were computed, with the same removal operator as in the rest of E1.
On V-JEPA2, the other contents are joined into neighbouring pairs to reduce the computation: exact group values need one model evaluation for every set of groups, so halving the number of groups makes exact values affordable on this larger model.

\begin{table}[pos=h]
\centering
\caption{The model's change measured by importance ($r_I$) and by the group Shapley value ($r_\Psi$), and the frame-level Shapley values of the target compared with each. Exact copies, largest number of copies. Medians over targets, with the interquartile range for $r_I$ and $r_\Psi$. $\rho$: Spearman rank correlation between $r_I$ and $r_\Psi$ across targets. Score per copy: $r_\phi$ divided by the reference named in the column (targets with both references positive).}
\label{tab:reference}
\begin{tabular}{lcccccc}
\toprule
 & & & & & \multicolumn{2}{c}{score per copy} \\
\cmidrule(lr){6-7}
model & targets & $r_I$ & $r_\Psi$ & $\rho$ & $/\,r_I$ & $/\,r_\Psi$ \\
\midrule
R3D-50  & 74  & 0.98 $[0.24, 3.24]$ & 1.09 $[0.88, 1.24]$ & 0.78 & 0.29 & 0.51 \\
R3D-18  & 90  & 1.30 $[0.41, 2.26]$ & 1.06 $[0.94, 1.21]$ & 0.81 & 0.29 & 0.46 \\
MC3-18  & 86  & 2.88 $[1.17, 4.34]$ & 1.02 $[0.11, 1.79]$ & 0.75 & 0.16 & 0.40 \\
V-JEPA2 & 45  & 0.85 $[0.23, 1.11]$ & 0.91 $[0.30, 1.16]$ & 0.72 & 0.22 & 0.24 \\
TRN     & 200 & 1.32 $[0.92, 2.32]$ & 1.12 $[0.97, 1.27]$ & 0.68 & 0.30 & 0.40 \\
\bottomrule
\end{tabular}
\end{table}

Table~\ref{tab:reference} shows three things.
\begin{itemize}
  \item \textbf{The two references agree in their median on four models.} On R3D-50, R3D-18, V-JEPA2 and TRN, the median changes are within 0.25 of each other, and across targets the two are rank-correlated ($\rho$ between 0.68 and 0.81). On R3D-50, R3D-18 and TRN, the group Shapley value varies much less between targets than importance does.
  \item \textbf{They disagree on MC3-18.} We compare the clip in which the target is shown nine times with the reference clip, in which it is shown once. By importance, the model depends on the target about 2.9 times as much in the first clip as in the reference clip; by the group Shapley value, the change is only about 1.0. In other words, removing all nine copies from the full clip lowers the output about 2.9 times as much as removing the single frame from the reference clip. But averaged over subsets of the other frames, the nine copies add about as much to the output as the single frame does.
  \item \textbf{The conclusion holds under both references.} The last two columns of Table~\ref{tab:reference} divide the change in the frame-level Shapley value of one copy, $r_\phi$, by each reference. With $r_I$, the ratio is 0.16--0.30; with $r_\Psi$, it is 0.24--0.51. On every model and with either reference, it is well below 1, so Shapley values dilute.
\end{itemize}

\section{Every frame shown several times}
\label{app:whole-repeat}

Proposition~\ref{prop:conflict} gives an exact prediction when the content is the whole clip: an efficient attribution method gives $r_\phi = r_I / m$.
For Shapley values this follows from the proof, so measuring it only checks our implementation.
The test matters for the other attribution methods.
Integrated Gradients is efficient on the logit scale only if its integral is computed accurately, and Grad-CAM and occlusion are not efficient, so the proposition does not cover them; Section~\ref{sec:why} argues that Grad-CAM falls by about the factor $m$ through the model's pooling.
We test these attribution methods on MC3-18, whose output hardly depends on the number of frames (Appendix~\ref{app:length}), so longer clips can be given to it directly.
We take the 16-frame clips of the first 100 E1 videos and show every frame $m = 2$ or $3$ times in a row, which gives clips of 32 and 48 frames, with the predicted class of the original clip.
Shapley values (64 random orderings, deletion) were computed on the first 20 of these videos, because they are costly on 48 frames.
We report $r_\phi / (r_I / m)$, which is 1 when the attribution method dilutes by exactly $m$, and the same ratio with the change in the logit difference $r_F$ in place of $r_I$.

\begin{table}[pos=h]
\centering
\caption{Every frame shown $m$ times, MC3-18. Medians over videos, with the interquartile range. $r_I$: the model's own change, $(v(N') - v(\emptyset)) / (v(N) - v(\emptyset))$. $r_F$: the change in the logit of the class minus its logit on the flat-frame baseline of Integrated Gradients. Videos whose prediction changed, or whose mean score on the original clip is not positive, are left out.}
\label{tab:whole-repeat}
\small
\setlength{\tabcolsep}{4pt}
\begin{tabular}{lcccccc}
\toprule
 & & & \multicolumn{2}{c}{$r_\phi / (r_I / m)$} & \multicolumn{2}{c}{$r_\phi / (r_F / m)$} \\
\cmidrule(lr){4-5} \cmidrule(lr){6-7}
attribution method & videos & $r_I$, $m = 3$ & $m = 2$ & $m = 3$ & $m = 2$ & $m = 3$ \\
\midrule
Shapley values        & 20 & 0.96 & 1.00 $[1.00, 1.00]$ & 1.00 $[1.00, 1.00]$ & 1.01 $[0.99, 1.03]$ & 1.00 $[0.97, 1.03]$ \\
Integrated Gradients  & 97 & 0.94 & 1.01 $[0.97, 1.07]$ & 1.03 $[0.96, 1.10]$ & 1.00 $[0.98, 1.03]$ & 1.01 $[0.97, 1.04]$ \\
Grad-CAM              & 97 & 0.94 & 0.94 $[0.88, 1.00]$ & 0.91 $[0.84, 0.99]$ & 0.92 $[0.88, 0.98]$ & 0.89 $[0.82, 0.96]$ \\
Occlusion             & 95 & 0.94 & 1.03 $[0.91, 1.13]$ & 1.02 $[0.89, 1.16]$ & 1.03 $[0.88, 1.13]$ & 1.01 $[0.84, 1.18]$ \\
\bottomrule
\end{tabular}
\end{table}

\begin{itemize}
  \item \textbf{The model barely changes.} Its own change $r_I$ is 0.94--0.97, so an attribution that follows the model would keep almost all of its score per frame. The median probability of the predicted class is 0.70 on the original clips, 0.66 with every frame shown twice and 0.65 with every frame shown three times, and the prediction stays the same in 97 of the 100 videos.
  \item \textbf{This does not contradict E1.} In E1, MC3-18's dependence on a target shown nine times grows about threefold (Section~\ref{sec:e1}). There, only the target is repeated, so it fills a larger share of the clip. Here every frame is repeated, so the share of each frame stays the same. MC3-18 averages its features over time before its classifier, so its output follows the share of each frame rather than the number of frames, which is consistent with both results.
  \item \textbf{Shapley values dilute by exactly $m$} (1.00 on every video), as the proof requires; this confirms the implementation.
  \item \textbf{Integrated Gradients dilutes by $m$ on the logit scale} (1.00--1.01), and within a few percent of $m$ on the probability scale.
  \item \textbf{Grad-CAM dilutes by slightly more than $m$} (0.91--0.94), so the division by the model's pooling is close to the factor $m$ even with the ReLU and an intermediate layer.
  \item \textbf{Occlusion also dilutes by about $m$} (1.02--1.03), although no property of its definition forces it to.
  \item \textbf{Leave-one-out is close to zero throughout.} Its mean absolute score per frame is only 0.022 of the output change $v(N) - v(\emptyset)$ on the original clip, because neighbouring frames of a 16-frame clip already stand in for each other, and it falls to 0.011 and 0.008 at $m = 2$ and $3$. Its mean score on the original clip is positive in only 15 videos, too few for a ratio.
\end{itemize}
In all four attribution methods with a usable ratio, sampling every frame $m$ times lowers the score of every frame to about $1/m$ of its value, while the model's dependence on the clip stays almost the same.

\paragraph{V-JEPA2.}
V-JEPA2 also accepts longer clips (Appendix~\ref{app:length}), so we ran the same test on its first 34 E1 videos with $m = 2$, and Shapley values on the first 20; Integrated Gradients was left out, because its scores do not add up on this model (Appendix~\ref{app:ig-steps}).
The model changes more than MC3-18: $r_I$ is 0.84--0.89.
Shapley values again dilute by exactly $m$ (1.00 $[1.00, 1.00]$, 14 videos).
Grad-CAM dilutes by about $m$, with a wide spread: 1.21 $[0.74, 1.62]$ (27 videos).
For leave-one-out and occlusion the ratio is not usable: the medians are $-0.46$ and $-0.07$, and the interquartile ranges span zero ($[-6.30, 2.33]$ and $[-2.68, 1.71]$, 17 and 22 videos), because their scores per frame on the original clip are close to zero.
On V-JEPA2 we ran this test with $m = 2$ only.

\section{Leave-one-out under freezing}
\label{app:loo-freeze}

On R3D-50, R3D-18 and TRN, frames are removed by freezing: a removed slot is filled with a kept neighbouring frame, and the output is averaged over a fill from the preceding and from the following kept frame.
Leave-one-out with this operator scores slot $i$ by
\begin{equation}
  \phi_i = v(N) - \tfrac{1}{2}\bigl[ f_c(x^{\leftarrow i}) + f_c(x^{\rightarrow i}) \bigr],
\end{equation}
where $x^{\leftarrow i}$ and $x^{\rightarrow i}$ are the clips in which slot $i$ is replaced by its preceding and following kept frame.
If the neighbour on one side shows the same content as slot $i$, the corresponding filled clip is identical to $x$.
This gives three cases for a slot $i$:
\begin{itemize}
  \item \textbf{interior copy:} both neighbours are copies of the same content. Both filled clips equal $x$, so $\phi_i = 0$ exactly.
  \item \textbf{edge copy:} one neighbour is a copy. One filled clip equals $x$, so $\phi_i$ is half the effect of filling the slot with the other neighbour.
  \item \textbf{single frame:} neither neighbour shows the same content.
\end{itemize}
A \emph{slot} is one position in the clip: R3D-50 and R3D-18 clips have 16 slots, and TRN clips have 8.
Leave-one-out gives one score per slot.
To build Table~\ref{tab:loo-freeze}, we took every E1 clip with exact copies (reference, target and control clips, from all videos), sorted each slot into one of the three cases above, and pooled the slots of each case across all clips.
Each cell gives the median absolute leave-one-out score of the slots in that case, and, in brackets, the number of slots the median is taken over.
For example, R3D-50 has 8{,}560 edge copies across all its clips, and the median of their scores is 0.008.
Every interior copy has a score of exactly zero.
In the reference clips of these models, each content is shown in two adjacent slots (the reallocation design, Section~\ref{sec:adding}), so every copy is an edge copy.
In a target clip with $m$ adjacent copies, at least $m - 2$ of them are interior copies, so the mean score per copy is at most $2/m$ of the edge score.
This accounts for the steep fall of the leave-one-out score per copy as the target is repeated more often on these models (dilution slope $\beta$ between $-2.60$ and $-1.38$, below the value $-1$ of an even split).

\begin{table}[pos=h]
\centering
\caption{Leave-one-out scores with freezing, for slots whose neighbours are copies of the same content on both sides (interior copy), on one side (edge copy), or on neither side (single frame). All E1 clips with exact copies. First row: the share of slots whose score is exactly zero. Other rows: the median absolute score, with the number of slots in brackets. The first and last slot of each clip are left out (see text).}
\label{tab:loo-freeze}
\begin{tabular}{lccc}
\toprule
 & interior copy & edge copy & single frame \\
\midrule
share of scores exactly 0, all models & 1.00 & 0.00--0.01 & 0.00 \\
R3D-50 & 0 (3{,}716) & 0.008 (8{,}560) & 0.019 (3{,}716) \\
R3D-18 & 0 (4{,}508) & 0.008 (9{,}678) & 0.018 (4{,}508) \\
TRN & 0 (808) & 0.018 (2{,}724) & 0.061 (808) \\
\bottomrule
\end{tabular}
\end{table}
A copy in the first or last slot of the clip has only one neighbour, so freezing fills it from that side alone.
If that neighbour is a copy, the filled clip again equals the input.
These slots are left out of the table (1{,}160 on R3D-50, 1{,}306 on R3D-18 and 852 on TRN); 48--53\% of their scores are exactly zero, and the rest are below 0.0015.

The result is not specific to exact copies in principle.
In a natural video, a slot whose neighbours are near-identical frames is filled with a near-identical frame, and its leave-one-out score is close to zero for the same reason.
But in E1, where the copies are exact, the score of an interior copy is zero regardless of the model.
Under deletion, removing a copy shortens the clip, so the input always changes and the score depends on the model.
R3D-50 accepts clips shorter than 16 frames, and E1 also computed leave-one-out with deletion on it (R3D-50's accuracy is 77.0\% with 15 frames and 79.4\% with 16, on 500 test videos).
At four times the reference number of copies, the median score per copy is 0.006 of its reference value with deletion, against 0.64 in the control clips.
With freezing, the same values are $-0.05$ and $0.39$.
So on R3D-50, leave-one-out gives copies almost no credit with either operator; the result does not come from the operator alone.
On MC3-18 and V-JEPA2, which use deletion throughout, the score per copy is 0.13 and 0.30 of its reference value.
On R3D-18 the operator matters much more.
We ran leave-one-out with deletion on the same 120 videos as the E1 run with freezing (R3D-18's accuracy is 82.2\% with 15 frames and 84.4\% with 16).
At four times the reference number of copies, the median score per copy is 0.36 of its reference value with deletion, against $-0.02$ with freezing; in the control clips it is 0.56 and 0.62.
The dilution slope is $0.00$ $[-0.26, 0.17]$ for the target and $+0.13$ $[-0.09, 0.38]$ for the control, against $-1.55$ for the target with freezing.
On all 345 videos with E1 conditions, the slope is $-0.19$ $[-0.31, -0.08]$ for the target and $+0.08$ $[0.02, 0.18]$ for the control.
The two slopes separate only on the larger sample because the scores are small and noisy.
The reference clip shows each content twice, so deleting one copy leaves the other, and the median reference score is only 0.015 in probability; for a third of the targets it is zero or negative, and these cannot be used.
The per-copy ratios $r_\phi$ are therefore widely spread (from $-0.42$ to $1.47$ for the middle half of targets at four times the reference copies), and 52\% of the target curves lose at least one non-positive point from the fit of $\beta$.
On MC3-18, where the reference clip shows each content once, every reference score is positive and the target's slope is clearly negative ($-0.77$, against $-0.14$ for the control).
The model's own dependence on the target rises to 1.30 times its reference value, so a score of 0.36 per copy still falls short of it, but the near-zero score obtained with freezing comes mostly from the operator.
TRN accepts only 8 frames, so deletion is not possible there.

\section{Occlusion and the response to the flat frame}
\label{app:flat-frame}

Occlusion replaces a slot with a flat frame: a frame in which every pixel has the same colour, the average colour that the model's input normalisation subtracts.
For R3D-50, R3D-18 and MC3-18 this is the average colour of Kinetics, the dataset they were pre-trained on; for TRN and V-JEPA2 it is the average colour of ImageNet.
The change in output then has two sources: the loss of the slot's content, and the presence of a frame that does not occur in natural videos.
Only the first is related to redundancy.

\paragraph{Measurement.}
For each content $C$ in an E1 reference clip, we compare two clips that remove the same slots, every slot that shows $C$, in two ways:
\begin{equation}
  \mathrm{occ}(C) = v(N) - f_c(x \text{ with every slot of } C \text{ flat}), \qquad
  I(C) = v(N) - v(N \setminus C).
\end{equation}
$I(C)$ uses the model's removal operator (deletion or freezing), so $D(C) = \mathrm{occ}(C) - I(C)$ is the effect of the flat frame relative to that operator.
On MC3-18 and V-JEPA2 each content is shown in one slot; on R3D-50, R3D-18 and TRN it is shown in two slots, and both are made flat.
The importance $I(C)$ of every content in these clips was already computed when the E1 clips were built.
We compute it again in the same run as $\mathrm{occ}(C)$, from the rebuilt clips, as a check that the clips are rebuilt exactly.
The two agree to within $8 \times 10^{-4}$, except on V-JEPA2, where the first computation used half-precision arithmetic and this one full precision (median difference 0.001).
We focus on contents in the lowest third of $|I(C)|$: removing them barely changes the output, so a large occlusion score must come from the flat frame.

\begin{table}[pos=h]
\centering
\caption{Occlusion of every slot of a content, $\mathrm{occ}(C)$, against the content's importance, $I(C)$. All contents of all E1 reference clips of each model, pooled. Rows 3--4: medians over the contents in the lowest third of $|I(C)|$, which the model barely depends on. Rows 5--6: medians over all contents.}
\label{tab:flat-frame}
\begin{tabular}{lccccc}
\toprule
 & MC3-18 & TRN & R3D-50 & R3D-18 & V-JEPA2 \\
\midrule
removal operator & deletion & freezing & freezing & freezing & deletion \\
videos (contents) & 265 (4{,}240) & 245 (980) & 220 (1{,}760) & 345 (2{,}760) & 34 (544) \\
$|I(C)|$, lowest third & 0.003 & 0.012 & 0.005 & 0.006 & 0.006 \\
$\mathrm{occ}(C)$, lowest third & \textbf{0.020} & \textbf{0.154} & 0.005 & 0.004 & 0.001 \\
$|D(C)|$, all & 0.025 & 0.206 & 0.041 & 0.026 & 0.037 \\
$|I(C)|$, all & 0.010 & 0.112 & 0.025 & 0.024 & 0.031 \\
\bottomrule
\end{tabular}
\end{table}

\paragraph{Results.}
On MC3-18 and TRN, the response to the flat frame dominates the occlusion score of unimportant content: occluding it lowers the output by about 7 and 13 times as much as removing it.
On these two models the flat frame also pushes the output in a consistent direction: $D(C) > 0$, meaning that occlusion lowers the output more than removal does, for 93\% of the contents on MC3-18 and 71\% on TRN.

On R3D-50, R3D-18 and V-JEPA2, occlusion and importance have similar medians for unimportant content, but this does not mean that the flat frame has no effect.
It has no consistent direction: $D(C) > 0$ for 63\% of the contents on R3D-50, 57\% on R3D-18 and 49\% on V-JEPA2, and $D(C) < 0$ for the rest.
Positive and negative differences cancel in the median of $D(C)$, but not in the median of $|D(C)|$, which is as large as the median $|I(C)|$ or larger (0.041 against 0.025 on R3D-50, and 0.037 against 0.031 on V-JEPA2).
So occlusion often gives a content a score far from its importance, upwards for some contents and downwards for others.
A consequence is that occlusion and importance put the contents in different orders.
We measure this with the Spearman rank correlation between $\mathrm{occ}(C)$ and $I(C)$ over all contents of a model: each content is ranked once by its occlusion score and once by its importance, and the correlation of the two rankings is computed.
A value of 1 means the two orders are identical, and 0 means they are unrelated.
The rank correlation is 0.31 on R3D-50, 0.57 on R3D-18 and 0.26 on V-JEPA2 (0.57 on MC3-18 and 0.32 on TRN).

\paragraph{Consequence for dilution.}
On every model, the occlusion score of a frame contains a part that comes from the flat frame, not from the loss of the frame's content, and this part is unrelated to redundancy.
Occlusion is therefore a less direct test of dilution than leave-one-out with deletion.
One result of occlusion is not explained by the flat frame.
On four models, the occlusion score of one copy of the target falls clearly as the target is repeated: its dilution slope is $-0.54$ to $-0.75$ (Table~\ref{tab:e1-beta}).
On R3D-50, it does not fall: the slope is $-0.04$ $[-0.19, +0.13]$, so the score of one copy stays about the same.
In the control clips of R3D-50, the score of the target even rises (slope $+0.24$).
We do not know why occlusion behaves differently on R3D-50.

\section{E1 data}
\label{app:e1-data}

\begin{table}[pos=h]
\centering
\caption{E1 data. Copies: the number of copies of the target relative to the reference clip. Pairs kept: the share of target--control pairs in which both clips keep the reference prediction, at each number of copies. R3D-18: the first 120 of 345 videos.}
\label{tab:e1-data}
\begin{tabular}{llcccc}
\toprule
model & design & videos & targets & copies & pairs kept \\
\midrule
R3D-50  & reallocation & 120 & 190 & $\times 2, 3, 4$ & 91\%, 82\%, 78\% \\
R3D-18  & reallocation & 120 & 197 & $\times 2, 3, 4$ & 96\%, 96\%, 94\% \\
MC3-18  & insertion    & 265 & 417 & $\times 3, 5, 9$ & 99\%, 98\%, 96\% \\
V-JEPA2 & insertion    & 34  & 57  & $\times 3, 5, 9$ & 93\%, 91\%, 89\% \\
TRN     & reallocation & 245 & 375 & $\times 2$       & 54\% \\
\bottomrule
\end{tabular}
\end{table}

\section{Per-copy ratios at every number of copies}
\label{app:per-copy}

Table~\ref{tab:per-copy} gives the per-copy ratio $r_\phi$ of every attribution method at every number of copies we tested, in the target clips and in the control clips, together with the model's own change $r_I$.
Table~\ref{tab:noise} repeats the last column of the target clips, and Figure~\ref{fig:bias-map} divides it by $r_I$ for each target.
On the four models with three numbers of copies, $r_\phi$ of the target falls at each step for every attribution method, except leave-one-out on V-JEPA2 (0.22, 0.20, 0.30) and leave-one-out with freezing on R3D-18, which stays near zero.
Over the same steps, $r_I$ stays between 0.87 and 1.32 on R3D-50, R3D-18, V-JEPA2 and TRN, and grows to 3.22 on MC3-18.
On V-JEPA2, Integrated Gradients scores do not add up to the logit change (Appendix~\ref{app:ig-steps}), so its values there are not reliable in either kind of clip.
Table~\ref{tab:fig2-ci} gives the points of Figure~\ref{fig:bias-map} with 95\% intervals, from 2,000 resamples of the videos.
Every interval lies below 1, except that of Grad-CAM on V-JEPA2.

\begin{table}[pos=!htbp]
\centering
\caption{The points of Figure~\ref{fig:bias-map}: $r_\phi / r_I$, median over targets, with 95\% intervals from resampling videos. Largest number of copies tested; exact copies. Leave-one-out uses deletion, except on TRN (freezing$^\dagger$).}
\label{tab:fig2-ci}
\small
\resizebox{\textwidth}{!}{%
\begin{tabular}{lccccc}
\toprule
attribution method & R3D-50 & R3D-18 & MC3-18 & V-JEPA2 & TRN \\
\midrule
Shapley values       & 0.28 $[0.19, 0.36]$ & 0.31 $[0.27, 0.37]$ & 0.14 $[0.13, 0.16]$ & 0.17 $[0.09, 0.31]$ & 0.29 $[0.25, 0.32]$ \\
Leave-one-out        & 0.06 $[-0.02, 0.30]$ & 0.13 $[0.02, 0.33]$ & 0.05 $[0.04, 0.05]$ & 0.49 $[0.28, 0.75]$ & 0.01 $[0.00, 0.04]^\dagger$ \\
Occlusion            & 0.28 $[0.17, 0.41]$ & 0.15 $[0.03, 0.30]$ & 0.08 $[0.08, 0.09]$ & 0.06 $[-0.06, 0.13]$ & 0.31 $[0.23, 0.40]$ \\
Integrated Gradients & 0.13 $[0.09, 0.18]$ & 0.36 $[0.27, 0.48]$ & 0.16 $[0.15, 0.18]$ & 0.01 $[-0.03, 0.05]$ & 0.58 $[0.52, 0.63]$ \\
Grad-CAM             & 0.37 $[0.27, 0.54]$ & 0.49 $[0.39, 0.59]$ & 0.15 $[0.14, 0.16]$ & 0.96 $[0.69, 1.43]$ & 0.62 $[0.55, 0.69]$ \\
\bottomrule
\end{tabular}}
\end{table}

\begin{table}[pos=!htbp]
\centering
\caption{Per-copy ratio $r_\phi$ of the target at each number of copies, relative to the reference clip, in the target clips and in the control clips. Exact copies; medians over the targets of the pairs that pass the gate. The row $r_I$ is the model's own change in dependence on the target, in the target clips. Shapley values use freezing on R3D-50, R3D-18 and TRN, and deletion on MC3-18 and V-JEPA2. Leave-one-out uses deletion, except on TRN; the rows marked $^\dagger$ use freezing and are partly fixed by the operator (Appendix~\ref{app:loo-freeze}). Play Fair is shown only on MC3-18 (32 targets); on R3D-50 its values mix content with clip length. Targets per model, from the fewest to the most copies: R3D-50 172, 155, 149; R3D-18 189, 190, 186 (the first 120 videos); MC3-18 411, 410, 400; V-JEPA2 53, 52, 51; TRN 202.}
\label{tab:per-copy}
\small
\begin{tabular}{lcccccc}
\toprule
 & \multicolumn{3}{c}{target clips} & \multicolumn{3}{c}{control clips} \\
\cmidrule(lr){2-4}\cmidrule(lr){5-7}
\multicolumn{7}{l}{\emph{R3D-50} \quad copies $\times 2$, $\times 3$, $\times 4$} \\
\midrule
$r_I$                       & 0.95 & 1.18 & 1.28    &      &      &      \\
Shapley values              & 0.76 & 0.69 & 0.62    & 0.99 & 0.98 & 0.99 \\
Leave-one-out               & 0.33 & 0.16 & 0.01    & 0.45 & 0.51 & 0.64 \\
Leave-one-out$^\dagger$     & 0.05 & $-0.02$ & $-0.05$ & 0.64 & 0.40 & 0.39 \\
Occlusion                   & 0.69 & 0.60 & 0.47    & 0.95 & 0.81 & 0.72 \\
Integrated Gradients        & 0.54 & 0.33 & 0.27    & 0.86 & 0.89 & 0.95 \\
Grad-CAM                    & 0.91 & 0.79 & 0.73    & 0.92 & 0.87 & 0.81 \\
\midrule
\multicolumn{7}{l}{\emph{R3D-18} \quad copies $\times 2$, $\times 3$, $\times 4$} \\
\midrule
$r_I$                       & 1.06 & 1.16 & 1.30    &      &      &      \\
Shapley values              & 0.72 & 0.60 & 0.52    & 1.00 & 1.04 & 1.07 \\
Leave-one-out               & 0.66 & 0.61 & 0.36    & 0.85 & 0.79 & 0.56 \\
Leave-one-out$^\dagger$     & 0.07 & 0.09 & $-0.02$ & 0.69 & 0.67 & 0.62 \\
Occlusion                   & 0.45 & 0.35 & 0.32    & 0.83 & 0.77 & 0.68 \\
Integrated Gradients        & 0.62 & 0.51 & 0.45    & 1.00 & 1.01 & 1.12 \\
Grad-CAM                    & 0.87 & 0.82 & 0.71    & 1.01 & 1.04 & 1.09 \\
\midrule
\multicolumn{7}{l}{\emph{MC3-18} \quad copies $\times 3$, $\times 5$, $\times 9$} \\
\midrule
$r_I$                       & 2.00 & 2.58 & 3.22    &      &      &      \\
Shapley values              & 0.77 & 0.65 & 0.48    & 0.90 & 0.85 & 0.73 \\
Play Fair                   & 0.81 & 0.68 & 0.48    & 0.91 & 0.85 & 0.71 \\
Leave-one-out               & 0.40 & 0.20 & 0.13    & 0.90 & 0.83 & 0.70 \\
Occlusion                   & 0.62 & 0.42 & 0.27    & 0.89 & 0.81 & 0.67 \\
Integrated Gradients        & 0.81 & 0.68 & 0.54    & 0.89 & 0.80 & 0.66 \\
Grad-CAM                    & 0.83 & 0.70 & 0.54    & 0.87 & 0.78 & 0.64 \\
\midrule
\multicolumn{7}{l}{\emph{V-JEPA2} \quad copies $\times 3$, $\times 5$, $\times 9$} \\
\midrule
$r_I$                       & 0.96 & 0.95 & 0.87    &      &      &      \\
Shapley values              & 0.50 & 0.30 & 0.16    & 1.00 & 1.10 & 0.86 \\
Leave-one-out               & 0.22 & 0.20 & 0.30    & 0.77 & 0.54 & 0.83 \\
Occlusion                   & 0.09 & 0.04 & 0.00    & 1.00 & 1.01 & 1.14 \\
Integrated Gradients        & 0.11 & 0.04 & 0.00    & 0.12 & 0.27 & 0.09 \\
Grad-CAM                    & 0.97 & 0.90 & 0.74    & 0.94 & 0.88 & 0.72 \\
\midrule
\multicolumn{7}{l}{\emph{TRN} \quad copies $\times 2$} \\
\midrule
$r_I$                       & 1.32 & & &               &      &      \\
Shapley values              & 0.50 & & &          0.98 &      &      \\
Leave-one-out$^\dagger$     & 0.02 & & &          1.03 &      &      \\
Occlusion                   & 0.55 & & &          1.09 &      &      \\
Integrated Gradients        & 0.84 & & &          0.97 &      &      \\
Grad-CAM                    & 0.96 & & &          1.00 &      &      \\
\bottomrule
\end{tabular}
\end{table}

\section{Exact and noisy copies}
\label{app:noise}

Every E1 condition was run with exact copies and with copies that have Gaussian noise added ($\sigma = 2/255$).
Table~\ref{tab:noise} compares the two at the largest number of copies.
Over every attribution method and every number of copies, the per-copy ratio $r_\phi$ differs between exact and noisy copies by at most 0.06 on R3D-50, R3D-18, MC3-18 and TRN, and by at most 0.11 on V-JEPA2, which has the fewest targets.

\begin{table}[pos=h]
\centering
\caption{Per-copy ratio $r_\phi$ of the target with exact and with noisy copies (exact / noisy), at the largest number of copies tested. Medians over targets. Shapley values use freezing on R3D-50, R3D-18 and TRN, and deletion on MC3-18 and V-JEPA2. Leave-one-out uses deletion, except on TRN (freezing$^\dagger$, partly fixed by the operator). Play Fair is shown only on MC3-18; on R3D-50 its values mix content with clip length. R3D-18: the first 120 videos.}
\label{tab:noise}
\small
\begin{tabular}{lccccc}
\toprule
attribution method & R3D-50 & R3D-18 & MC3-18 & V-JEPA2 & TRN \\
 & ($\times 4$) & ($\times 4$) & ($\times 9$) & ($\times 9$) & ($\times 2$) \\
\midrule
Shapley values       & 0.62 / 0.62 & 0.52 / 0.51 & 0.48 / 0.48 & 0.16 / 0.11 & 0.50 / 0.49 \\
Play Fair            & --          & --          & 0.48 / 0.49 & --          & -- \\
Leave-one-out        & 0.01 / $-0.01$ & 0.36 / 0.37 & 0.13 / 0.13 & 0.30 / 0.26 & 0.02 / 0.03$^\dagger$ \\
Occlusion            & 0.47 / 0.50 & 0.32 / 0.34 & 0.27 / 0.28 & 0.00 / 0.07 & 0.55 / 0.57 \\
Integrated Gradients & 0.27 / 0.27 & 0.45 / 0.45 & 0.54 / 0.54 & 0.00 / 0.01 & 0.84 / 0.86 \\
Grad-CAM             & 0.73 / 0.74 & 0.71 / 0.73 & 0.54 / 0.55 & 0.74 / 0.74 & 0.96 / 0.97 \\
\bottomrule
\end{tabular}
\end{table}

\section{Dilution slopes in the target and control clips}
\label{app:e1-beta}

Table~\ref{tab:e1-beta} gives the dilution slope $\beta$ of the target in the target clips and in the control clips.
A fall that is caused by repeating the target appears as a negative slope in the target clips and a slope close to zero in the control clips.
On MC3-18, the control slopes of every attribution method lie between $-0.18$ and $-0.12$: the control clip is longer, and the model's own dependence on the target falls slightly in it (Table~\ref{tab:e1-rI}).

\begin{table}[pos=h]
\centering
\caption{Dilution slope $\beta$ of the target, with 95\% bootstrap intervals, in the target clips and in the control clips. Exact copies. $\beta = 0$: the score of one copy does not change; $\beta = -1$: it falls as an even split among the copies. Shapley values and leave-one-out use the removal operators of Table~\ref{tab:noise}; leave-one-out on TRN uses freezing. R3D-18 leave-one-out: deletion on 120 videos. TRN has one number of copies, so its slope comes from one point.}
\label{tab:e1-beta}
\resizebox{\textwidth}{!}{%
\begin{tabular}{llccccc}
\toprule
attribution method & clip & R3D-50 & R3D-18 & MC3-18 & V-JEPA2 & TRN \\
\midrule
Shapley values        & target  & $-$0.37 [$-$0.40, $-$0.33] & $-$0.47 [$-$0.50, $-$0.44] & $-$0.31 [$-$0.32, $-$0.28] & $-$0.71 [$-$0.86, $-$0.55] & $-$0.94 [$-$1.11, $-$0.81] \\
                      & control & $-$0.01 [$-$0.04, $+$0.01] & $+$0.03 [$+$0.02, $+$0.06] & $-$0.12 [$-$0.14, $-$0.11] & $-$0.02 [$-$0.08, $+$0.06] & $-$0.03 [$-$0.08, $+$0.02] \\
Leave-one-out         & target  & $-$0.27 [$-$0.72, $-$0.15] & 0.00 [$-$0.26, $+$0.17] & $-$0.77 [$-$0.84, $-$0.70] & $-$0.48 [$-$0.69, $-$0.22] & $-$2.60 [$-$3.19, $-$2.25] \\
                      & control & $+$0.17 [$-$0.18, $+$0.43] & $+$0.13 [$-$0.09, $+$0.38] &$-$0.14 [$-$0.16, $-$0.13] & $-$0.05 [$-$0.16, $+$0.09] & $+$0.25 [$+$0.06, $+$0.46] \\
Occlusion             & target  & $-$0.04 [$-$0.19, $+$0.13] & $-$0.54 [$-$0.64, $-$0.16] & $-$0.53 [$-$0.58, $-$0.49] & $-$0.75 [$-$1.21, $-$0.58] & $-$0.75 [$-$0.94, $-$0.52] \\
                      & control & $+$0.24 [$+$0.13, $+$0.41] & $-$0.08 [$-$0.22, $+$0.05] & $-$0.16 [$-$0.17, $-$0.15] & $+$0.09 [$-$0.03, $+$0.34] & $+$0.17 [$-$0.02, $+$0.33] \\
Integrated Gradients  & target  & $-$0.66 [$-$0.81, $-$0.51] & $-$0.58 [$-$0.66, $-$0.50] & $-$0.25 [$-$0.27, $-$0.23] & $-$1.45 [$-$1.98, $-$1.24] & $-$0.21 [$-$0.28, $-$0.16] \\
                      & control & $+$0.02 [$-$0.10, $+$0.10] & $+$0.07 [$-$0.02, $+$0.12] & $-$0.16 [$-$0.16, $-$0.15] & $-$0.46 [$-$0.88, $-$0.12] & $-$0.02 [$-$0.07, $+$0.04] \\
Grad-CAM              & target  & $-$0.19 [$-$0.31, $-$0.12] & $-$0.23 [$-$0.27, $-$0.17] & $-$0.25 [$-$0.26, $-$0.23] & $-$0.08 [$-$0.17, $-$0.02] & $-$0.05 [$-$0.07, $-$0.02] \\
                      & control & $-$0.15 [$-$0.23, $-$0.09] & $+$0.06 [$-$0.01, $+$0.10] & $-$0.18 [$-$0.18, $-$0.17] & $-$0.11 [$-$0.15, $-$0.08] & 0.00 [$-$0.02, $+$0.02] \\
\bottomrule
\end{tabular}}
\end{table}

\section{Models}
\label{app:models}

\begin{table}[pos=h]
\centering
\caption{Models, and their accuracy after frames are removed with the model's removal operator. Accuracy is measured with our frame sampling and preprocessing, on the same videos for the full clip and the clips with frames removed (500 test videos; all 1,044 videos of our SSv2 subset for TRN). A clip with $k$ frames left uses $k$ evenly spaced frames; with deletion it has $k$ frames, and with freezing each of them is repeated to fill the 16 slots (8 on TRN). A quarter removed means 12 of 16 frames left (6 of 8 on TRN), half removed 8 of 16 (4 of 8). In parentheses: the accuracy after removal as a share of the accuracy on the full clip. Removal also takes away content, so these shares include the loss of information as well as any effect of the operator. TRN was trained on Something-Something v1 and is tested on SSv2 videos. The duplication design is explained in Section~\ref{sec:adding}.}
\label{tab:models}
\small
\setlength{\tabcolsep}{4pt}
\begin{tabular}{llcllccc}
\toprule
 & & & & & \multicolumn{3}{c}{accuracy} \\
\cmidrule(lr){6-8}
model & data & frames & removal & design in E1 & full clip & a quarter removed & half removed \\
\midrule
R3D-50  & UCF101 & 16 & freezing & reallocation & 79.4\%   & 79.8\% (100\%) & 77.6\% (98\%) \\
R3D-18  & UCF101 & 16 & freezing & reallocation & 84.4\%   & 83.4\% (99\%)  & 81.8\% (97\%) \\
MC3-18  & UCF101 & 16 & deletion & insertion    & 88.0\%   & 87.6\% (100\%) & 87.2\% (99\%) \\
V-JEPA2 & SSv2   & 16 & deletion & insertion    & 68.2\%   & 67.6\% (99\%)  & 64.6\% (95\%) \\
TRN     & SSv2   & 8  & freezing & reallocation & 29.4\%   & 27.5\% (94\%)  & 25.9\% (88\%) \\
\bottomrule
\end{tabular}
\end{table}

\paragraph{Expected accuracy (condition~1 of Section~\ref{sec:requirements}).}
Table~\ref{tab:expected-acc} compares each model's accuracy in our setup with the accuracy reported for its checkpoint.

\begin{table}[pos=h]
\centering
\caption{Expected accuracy: each model's accuracy in our setup, against the accuracy reported for its checkpoint.}
\label{tab:expected-acc}
\small
\begin{tabular}{lllll}
\toprule
model & our accuracy & evaluated on & reported & source of the reported value \\
\midrule
R3D-50  & 79.4\%  & 500 UCF101 test videos       & --      & none reported (see text) \\
R3D-18  & 82.95\% & UCF101 test split 1 (3,782)  & 83.43\% & checkpoint's model card, same split \\
MC3-18  & 86.83\% & UCF101 test split 1 (3,782)  & 87.05\% & checkpoint's model card, same split \\
V-JEPA2 & 68.2\%  & 500 SSv2 test videos         & 73.7\%  & official repository, ViT-L probe \\
TRN     & 29.4\%  & 1,044 SSv2 test videos       & 34.4\%  & \citet{zhou2018temporal}, v1 validation set \\
\bottomrule
\end{tabular}
\end{table}

R3D-18 and MC3-18 match the reported values only if the classes are ordered alphabetically, which is the order the checkpoints were trained with; with the order of the dataset's class list, four classes are never predicted correctly.
For V-JEPA2, we give the model one clip of 16 evenly spaced frames per video, with the checkpoint's own preprocessing, and the reported value may average over several clips and crops per video.
The R3D-50 checkpoint was obtained from a third party.
It is the 3D ResNet-50 released with the code of \citet{kensho_hara_bb74ffbe}, trained on Kinetics-700 (\texttt{r3d50\_K\_200ep}), with its final linear layer replaced and trained on UCF101 split 1 for 200 epochs.
We checked this against the released weights: every other learned weight is identical, and only the batch-normalisation statistics differ, which are re-estimated on UCF101 during training.
No accuracy is reported for this checkpoint, so the table gives only ours.
The TRN checkpoint released by the authors of TRN that we use was trained on Something-Something v1, which has the same 174 classes as SSv2 but different videos, so its reported value is on v1.
On the full SSv2 test folder it reaches 33.6\%.
Its accuracy is therefore low, but within 5 points of what the checkpoint reaches on its own dataset.
In E1 we use only the videos whose reference clip it classifies correctly: 266 of 1,044, and 245 after removing the videos in which no content has an importance above 0.01. So the low accuracy mainly reduces the number of videos we can use.

\section{The number of steps of Integrated Gradients}
\label{app:ig-steps}

Integrated Gradients approximates its integral with a Riemann sum, and its scores add up to $F(x) - F(\bar{x})$ only if the sum is accurate.
E1 uses 32 steps.
To check this, we took the reference clip and the target clip with the most copies of the first 10 E1 videos (4 on V-JEPA2, which is slower), and computed Integrated Gradients with 32, 128 and 256 steps.
For each clip we compare the sum of the scores with the logit change, and for each video we recompute the per-copy ratio $r_\phi$ of E1.

\begin{table}[pos=h]
\centering
\caption{Integrated Gradients with 32, 128 and 256 steps. Sum / change: the sum of the frame scores divided by $F(x) - F(\bar{x})$, which is 1 when the scores add up; median over clips with the interquartile range, and the median of its distance from 1. Per-copy ratio: the E1 change in the score of one copy of the target, median over videos with the interquartile range. Videos whose reference score of the target is not positive are left out of the ratio.}
\label{tab:ig-steps}
\small
\setlength{\tabcolsep}{4pt}
\begin{tabular}{lccccc}
\toprule
model & steps & clips & sum / change & $|$sum / change $- 1|$ & $r_\phi$ (videos) \\
\midrule
R3D-50  & 32  & 20 & 0.95 $[0.89, 1.11]$ & 0.114 & 0.18 $[-0.39, 0.24]$ (9) \\
        & 256 & 20 & 1.00 $[0.99, 1.01]$ & 0.012 & 0.21 $[0.01, 0.25]$ (8) \\
R3D-18  & 32  & 20 & 1.00 $[0.94, 1.06]$ & 0.062 & 0.48 $[0.44, 0.84]$ (9) \\
        & 256 & 20 & 1.00 $[0.99, 1.01]$ & 0.006 & 0.50 $[0.43, 0.83]$ (10) \\
MC3-18  & 32  & 20 & 1.01 $[0.91, 1.04]$ & 0.043 & 0.48 $[0.43, 0.58]$ (10) \\
        & 256 & 20 & 1.00 $[1.00, 1.00]$ & 0.002 & 0.50 $[0.47, 0.56]$ (10) \\
V-JEPA2 & 32  & 8  & 1.19 $[0.83, 1.52]$ & 0.572 & $-0.07$ $[-0.12, -0.03]$ (3) \\
        & 128 & 8  & 1.11 $[0.78, 1.50]$ & 0.460 & 0.03 $[0.01, 0.04]$ (2) \\
        & 256 & 8  & 1.22 $[0.88, 1.53]$ & 0.340 & 0.00 $[-0.12, 0.12]$ (3) \\
\bottomrule
\end{tabular}
\end{table}

On the three 3D convolutional networks, 32 steps give sums within 4--11\% of the logit change, and 256 steps within about 1\%; $r_\phi$ changes by at most 0.03 between 32 and 256 steps.
So the E1 results for Integrated Gradients on these models do not depend on the number of steps.
On V-JEPA2, the sums do not converge: on single clips they move in both directions as the number of steps grows, for example from 4.4 to 1.9 to 39.1 against a logit change of 14.7, so the gradients along the path vary too much for a Riemann sum of 256 steps.
Its scores are therefore not efficient in practice, and Proposition~\ref{prop:conflict} does not explain its dilution.
The per-copy ratio $r_\phi$ stays close to zero at every number of steps, as in E1 (0.006), but on only 2--3 videos.
The check could not be run on TRN, whose checkpoint could not be downloaded in the environment we used.

\section{Does TRN react to exact repeats?}
\label{app:trn-freeze}

TRN accepts exactly 8 frames, so the test of Appendix~\ref{app:operator}, which compares a short clip with a clip of repeated frames, cannot be run on it.
Instead, for each of the 1,044 SSv2 videos we build four 8-frame clips.
The \emph{frozen} clip samples $k$ frames and shows each in a block of consecutive slots, as freezing does.
The \emph{neighbour} clip keeps the same blocks, but the $j$-th extra slot of a block holds the frame $j$ steps later in the video, so it shows nearly the same content without exact repeats.
The \emph{normal} clip is TRN's usual input of 8 evenly spaced frames, and the \emph{shifted} clip moves each of these frames one frame later in the video.
The shifted clip measures how much TRN's output changes when frames are replaced by their neighbours in the video, with no repeats.
If the frozen and neighbour clips differ no more than this, TRN does not react to exact repeats as such.

\begin{table}[pos=h]
\centering
\caption{TRN on frozen clips and on clips that show nearly the same content without exact repeats. Same prediction: the share of videos where the two clips give the same class. $|\Delta z|$: the median absolute difference of the logit of the class predicted on the normal clip. $\Delta p$: the mean difference of its probability, first clip minus second, with 95\% bootstrap interval over videos. All 1,044 videos.}
\label{tab:trn-freeze}
\small
\begin{tabular}{lccccc}
\toprule
clips compared & $k$ & accuracy & same prediction & $|\Delta z|$ & $\Delta p$ \\
\midrule
normal vs shifted & 8 & 29.4\% / 27.0\% & 75.6\% & 0.75 & $+0.046$ $[+0.036, +0.056]$ \\
frozen vs neighbour & 4 & 25.9\% / 25.9\% & 83.4\% & 0.50 & $-0.014$ $[-0.021, -0.008]$ \\
frozen vs neighbour & 6 & 27.5\% / 28.1\% & 90.1\% & 0.24 & $-0.007$ $[-0.011, -0.003]$ \\
normal vs frozen & 4 & 29.4\% / 25.9\% & 64.0\% & 1.29 & $+0.108$ $[+0.094, +0.122]$ \\
normal vs neighbour & 4 & 29.4\% / 25.9\% & 66.2\% & 1.18 & $+0.094$ $[+0.080, +0.107]$ \\
\bottomrule
\end{tabular}
\end{table}

The frozen and neighbour clips are equally accurate, and they agree more closely than the normal and shifted clips: they give the same class for 83--90\% of videos, against 76\%, and their logits differ by less (Table~\ref{tab:trn-freeze}).
Going from 8 frames to 4, the probability of the predicted class falls by 0.094 without exact repeats and by 0.108 with them, so most of the loss comes from the removed content.
The exact repeats lower the probability by a further 0.014 with 4 frames and 0.007 with 6; the intervals exclude zero, so this effect is real, but it is small.
On the 307 videos that TRN classifies correctly, the results are the same: the frozen and neighbour clips give the same class for 88\% ($k = 4$) and 95\% ($k = 6$) of videos, against 84\% for the normal and shifted clips, and the extra effect of the repeats is $-0.011$ $[-0.023, +0.001]$ and $-0.008$ $[-0.016, -0.001]$.

\section{Clip length and the choice of removal operator}
\label{app:length}

We ran two checks per model on 500 test videos.
The first samples $T$ frames evenly across each video (Table~\ref{tab:length-t2}), for $T$ between 1 and 24 (every value from 1 to 24 on R3D-50; 1 to 18, 20 and 24 on R3D-18 and MC3-18; 1, 2, 4, \dots, 16, 18, 20 and 24 on V-JEPA2; and even values up to 16 on VideoMAE, which accepts at most 16 frames).
Every extra frame is new content, so accuracy should rise smoothly; a sudden jump points to the architecture.
The second takes the $k$ frames that the first check uses for $T = k$, and shows them in two ways (Table~\ref{tab:length-t3}): as a clip of $k$ frames, and as a clip of 16 frames in which each frame is repeated several times in a row, in its original order. When 16 is not a multiple of $k$, some frames are repeated once more than others; for example, with $k = 3$ the frames are repeated 6, 5 and 5 times.
We use every $k$ from 1 to 16 on R3D-50; $k = 1, 2, 4, 6, \dots, 16$ on R3D-18, MC3-18 and V-JEPA2; and even $k$ from 2 to 16 on VideoMAE, which processes frames in pairs.
At $k = 16$ the two clips are identical, so this value is the reference.
The two clips differ in length and in whether frames are repeated, so we read them together with the original clip ($k = 16$), as described in Section~\ref{sec:removal}.
For example, on R3D-50 with $k = 4$, the clip with repeated frames reaches 78.4\%, close to the original's 79.4\%, while the short clip reaches 25.6\%: the loss comes from the length.
On VideoMAE with $k = 8$, the clip with repeated frames reaches 45.6\% and the short clip 66.4\%: the loss comes from the repetition.
On V-JEPA2, both clips lose accuracy together as $k$ falls (47.2\% and 50.4\% at $k = 4$, against 68.2\% for the original): the loss comes from having fewer distinct frames.

\begin{table}[pos=h]
\centering
\caption{Accuracy (\%) with $T$ frames sampled evenly from the video. -- : not tested.}
\label{tab:length-t2}
\setlength{\tabcolsep}{4pt}
\begin{tabular}{lcccccccccccc}
\toprule
$T$ & 3 & 4 & 5 & 8 & 9 & 10 & 14 & 15 & 16 & 17 & 18 & 24 \\
\midrule
R3D-50  & 24.8 & 25.6 & 31.8 & 36.4 & 64.8 & 66.8 & 74.4 & 77.0 & 79.4 & 69.2 & 68.4 & 66.4 \\
R3D-18  & 58.8 & 63.0 & 75.8 & 74.6 & 80.8 & 82.4 & 83.6 & 82.2 & 84.4 & 79.8 & 81.8 & 82.0 \\
MC3-18  & 86.6 & 86.8 & 87.0 & 87.2 & 87.6 & 87.2 & 87.8 & 87.8 & 88.0 & 87.8 & 88.6 & 88.2 \\
V-JEPA2 & --   & 47.2 & --   & 64.6 & --   & 66.8 & 69.0 & 67.2 & 68.2 & --   & 68.4 & 67.8 \\
\bottomrule
\end{tabular}
\end{table}

\begin{table}[pos=h]
\centering
\caption{Accuracy (\%) with the same $k$ distinct frames, shown as a clip of $k$ frames (short) and as a clip of 16 frames in which each frame is repeated several times in a row (repeated). At $k = 16$ both are the original clip. -- : not tested.}
\label{tab:length-t3}
\begin{tabular}{llccccccc}
\toprule
 & $k$ & 1 & 2 & 4 & 6 & 8 & 12 & 16 \\
\midrule
R3D-50   & short    & 15.6 & 17.4 & 25.6 & 35.0 & 36.4 & 71.8 & 79.4 \\
         & repeated & 63.8 & 72.8 & 78.4 & 77.6 & 77.6 & 79.8 & 79.4 \\
\midrule
R3D-18   & short    & 37.8 & 52.0 & 63.0 & 76.2 & 74.6 & 81.6 & 84.4 \\
         & repeated & 67.8 & 75.4 & 81.4 & 82.4 & 81.8 & 83.4 & 84.4 \\
\midrule
MC3-18   & short    & 78.2 & 85.4 & 86.8 & 87.0 & 87.2 & 87.6 & 88.0 \\
         & repeated & 78.6 & 85.0 & 86.4 & 87.2 & 87.2 & 87.2 & 88.0 \\
\midrule
V-JEPA2  & short    & 12.2 & 26.0 & 47.2 & 57.0 & 64.6 & 67.6 & 68.2 \\
         & repeated & 14.4 & 24.4 & 50.4 & 60.8 & 62.4 & 68.6 & 68.2 \\
\midrule
VideoMAE & short    & --   & 42.4 & 56.2 & 63.2 & 66.4 & 73.6 & 76.0 \\
         & repeated & --   & 40.4 & 43.0 & 53.4 & 45.6 & 66.8 & 76.0 \\
\bottomrule
\end{tabular}
\end{table}

\paragraph{What the checks show.}
\begin{itemize}
  \item \textbf{R3D-50 and R3D-18} depend strongly on length. With the same frames, short clips are much less accurate than the same frames repeated to 16 slots: by 41--55 points on R3D-50 for 8 or fewer frames, and by up to 30 points on R3D-18. Accuracy also falls when the clip is longer than 16 frames. Deletion would mix the effect of length with the effect of content, so these models use freezing. Between 15 and 16 frames the difference is 2.4 points on R3D-50 and 2.2 points on R3D-18, small enough for leave-one-out with deletion, which only ever removes one frame.
  \item \textbf{MC3-18} hardly depends on length: the two ways of showing the same frames differ by at most 0.4 points. It uses deletion.
  \item \textbf{V-JEPA2} also hardly depends on length: the two differ by at most 3.8 points, in both directions. It uses deletion.
  \item \textbf{TRN} accepts exactly 8 frames, so it uses freezing.
  \item \textbf{VideoMAE} is less accurate when frames are repeated, by up to 20.8 points (8 frames repeated to 16). It processes frames in pairs, and a pair of identical frames changes its output whatever the frames show. Repeating a frame therefore changes the model's behaviour, so we do not use VideoMAE.
\end{itemize}

\paragraph{Adding copies to VideoMAE.}
\label{app:videomae}
Deletion is a valid removal operator for VideoMAE, because short clips are never less accurate than the same frames repeated to 16 slots.
The problem is adding copies, which every design of E1 does.
\begin{itemize}
  \item \textbf{Insertion} is impossible: VideoMAE's position table covers exactly 16 frames, and a longer clip stops the model with an error.
  \item \textbf{Reallocation} shows every frame twice in its reference clip, so every pair holds two identical frames. On 50 videos (43 kept), this reference keeps the prediction of the original clip in only 37.2\% of videos, against 94.1--95.7\% on R3D-50 and R3D-18 and 87.8\% on TRN.
  \item \textbf{Replacement} keeps the original 16-frame clip as the reference. To show a frame $m$ times, its $m - 1$ copies take the place of neighbouring frames, always replacing whole pairs. We ran this design on 50 videos, of which 33 were kept, with 57 targets.
  The repeated clips look normal to the model: they keep the prediction of the reference clip in 86--96\% of cases.
  The problem is the importance of the repeated frame (Table~\ref{tab:videomae}).
  In the reference clip, removing the target lowers the probability of the predicted class, by a median of 0.05--0.07.
  After the target is repeated, removing all its copies does the opposite: it raises the probability, so the importance becomes negative.
  The same happens when we repeat the least important frame of the clip instead (the control clip).
  In the reference clip, its importance is only about 0.001, but after repetition it also becomes negative, by about as much as the target's.
  Both effects grow with $m$.
  So before repetition, the target is 50--65 times as important as the least important frame, but after repetition the model's importance no longer tells the two apart.
  A likely reason is the one given above: a pair of identical frames changes VideoMAE's output whatever the frames show.
\end{itemize}
So the model's dependence on a repeated frame does not depend on what the frame shows, and condition~4 of Section~\ref{sec:requirements} fails.
Repeating whole pairs of frames instead of single frames would avoid pairs of identical frames, but it would repeat a short motion rather than one frame, so we did not pursue it.

\begin{table}[pos=h]
\centering
\caption{VideoMAE with the replacement design: importance $I$ of the target and of the least important frame, in the reference clip and after each is repeated $m$ times (target clip and control clip). Medians over the 57 targets of 33 videos; exact copies.}
\label{tab:videomae}
\begin{tabular}{ccccc}
\toprule
 & \multicolumn{2}{c}{target} & \multicolumn{2}{c}{least important frame} \\
\cmidrule(lr){2-3} \cmidrule(lr){4-5}
$m$ & reference & repeated & reference & repeated \\
\midrule
2 & $+0.052$ & $-0.011$ & $+0.001$ & $-0.020$ \\
4 & $+0.063$ & $-0.028$ & $+0.001$ & $-0.033$ \\
6 & $+0.065$ & $-0.058$ & $+0.001$ & $-0.049$ \\
8 & $+0.066$ & $-0.062$ & $+0.001$ & $-0.083$ \\
\bottomrule
\end{tabular}
\end{table}

\section{Proof of Proposition~\ref{prop:group}}
\label{app:group-proof}

Let $k = |\mathcal{G}|$ and $w(s) = s!\,(k - s - 1)!/k!$.
For a group $G$, the Shapley value of the group game is
\begin{equation*}
  \Psi_G = \sum_{\mathcal{S} \subseteq \mathcal{G} \setminus \{G\}} w(|\mathcal{S}|) \bigl[ u(\mathcal{S} \cup \{G\}) - u(\mathcal{S}) \bigr].
\end{equation*}
The matching $G \mapsto G'$ maps each set $\mathcal{S} \subseteq \mathcal{G} \setminus \{G\}$ to a set $\mathcal{S}' \subseteq \mathcal{G}' \setminus \{G'\}$ of the same size, and every such set of $\mathcal{G}'$ arises once, so $\Psi'_{G'}$ is the same sum with $u'(\mathcal{S}' \cup \{G'\}) - u'(\mathcal{S}')$ in the bracket.
Write $d(\mathcal{T}) = u'(\mathcal{T}') - u(\mathcal{T})$, so that $|d(\mathcal{T})| \le \delta$ for every $\mathcal{T}$.
Subtracting the two sums gives
\begin{equation*}
  \Psi'_{G'} - \Psi_G = \sum_{\mathcal{S} \subseteq \mathcal{G} \setminus \{G\}} w(|\mathcal{S}|) \bigl[ d(\mathcal{S} \cup \{G\}) - d(\mathcal{S}) \bigr].
\end{equation*}
The weights are non-negative, and there are $\binom{k-1}{s}$ sets of size $s$, with $\binom{k-1}{s} w(s) = 1/k$, so the weights sum to $1$ over $s = 0, \dots, k-1$.
Each bracket lies in $[-2\delta, 2\delta]$, hence $|\Psi'_{G'} - \Psi_G| \le 2\delta$.
If $\delta = 0$, every bracket is zero and $\Psi'_{G'} = \Psi_G$. \hfill $\square$

If only one group $H$ changes, so that $d(\mathcal{T}) = 0$ for every $\mathcal{T}$ that does not contain $H$, the bound for $H$ itself improves to $\delta$, because $d(\mathcal{S}) = 0$ in every bracket.

\section{Redundancy and rankings in natural videos}
\label{app:e23}

Table~\ref{tab:e2-redundancy} gives the redundancy $\mathrm{Red}(G)$ of DINOv2 groups by group size (Section~\ref{sec:e2}); fixed windows of the same size give similar values.
Table~\ref{tab:e3} gives the ranking test of Section~\ref{sec:e3} for Shapley values, and Table~\ref{tab:e3-other} the difference in gain for the other attribution methods.

\begin{table}[pos=h]
\centering
\caption{Redundancy $\mathrm{Red}(G) = 1 - \sum_{i \in G} I(\{i\}) / I(G)$ of groups with $I(G) > 0.02$, by group size. Medians over groups. $\mathrm{Red}$ close to 1: single-frame removal does not see the group's importance.}
\label{tab:e2-redundancy}
\begin{tabular}{lcccc}
\toprule
group size & MC3-18 & R3D-18 & R3D-50 & V-JEPA2 \\
\midrule
2 frames    & 0.15 & 0.35 & 0.37 & 0.68 \\
3--4 frames & 0.30 & 0.58 & 0.70 & 0.61 \\
5--8 frames & 0.56 & 0.83 & 0.81 & 0.93 \\
\bottomrule
\end{tabular}
\end{table}

\begin{table}[pos=h]
\centering
\caption{Ranking test in natural clips with Shapley values (mean score per frame). Inversion rates for pairs in which the more important segment $A$ has at least twice as many frames as $B$, and for pairs of about equal size. Difference in gain: unequal minus equal, each gain relative to its chance level, with 95\% interval from resampling videos; negative values mean that the longer, more important part is ranked worse. Bold: the interval excludes zero. Pairs: unequal / equal size.}
\label{tab:e3}
\begin{tabular}{lccccc}
\toprule
model & $k$ & $A$ at least $2\times$ longer & equal size & difference in gain & pairs \\
\midrule
V-JEPA2 & 4 & 0.42 & 0.25 & $\mathbf{-0.20}$ $[-0.33, -0.06]$ & 125 / 172 \\
V-JEPA2 & 8 & 0.32 & 0.19 & $\mathbf{-0.14}$ $[-0.23, -0.06]$ & 619 / 632 \\
R3D-50  & 4 & 0.27 & 0.23 & $-0.05$ $[-0.15, +0.06]$ & 230 / 213 \\
R3D-50  & 8 & 0.28 & 0.15 & $\mathbf{-0.15}$ $[-0.20, -0.10]$ & 1{,}046 / 913 \\
R3D-18  & 4 & 0.29 & 0.19 & $\mathbf{-0.12}$ $[-0.19, -0.04]$ & 313 / 324 \\
R3D-18  & 8 & 0.16 & 0.11 & $\mathbf{-0.07}$ $[-0.10, -0.03]$ & 1{,}213 / 1{,}195 \\
MC3-18  & 4 & 0.18 & 0.11 & $-0.05$ $[-0.13, +0.02]$ & 158 / 285 \\
MC3-18  & 8 & 0.12 & 0.12 & $+0.01$ $[-0.03, +0.05]$ & 653 / 977 \\
\bottomrule
\end{tabular}
\end{table}

\begin{table}[pos=h]
\centering
\caption{Difference in gain in the ranking test for the other attribution methods (mean score per frame), $k = 4$ / $k = 8$. Bold: the 95\% interval excludes zero.}
\label{tab:e3-other}
\begin{tabular}{lcccc}
\toprule
attribution method & V-JEPA2 & R3D-50 & R3D-18 & MC3-18 \\
\midrule
Occlusion            & $\mathbf{-0.14}$ / $\mathbf{-0.16}$ & $+0.04$ / $+0.01$ & $-0.04$ / $-0.01$ & $-0.06$ / $\mathbf{-0.05}$ \\
Leave-one-out        & $+0.00$ / $-0.03$ & $+0.05$ / $-0.05$ & $\mathbf{-0.11}$ / $\mathbf{-0.08}$ & $-0.04$ / $-0.02$ \\
Integrated Gradients & $-0.06$ / $-0.04$ & $-0.05$ / $-0.01$ & $\mathbf{-0.13}$ / $-0.03$ & $-0.03$ / $+0.00$ \\
Grad-CAM             & $+0.06$ / $+0.01$ & $-0.02$ / $-0.01$ & $\mathbf{-0.21}$ / $-0.05$ & $-0.09$ / $\mathbf{-0.07}$ \\
\bottomrule
\end{tabular}
\end{table}

\section{Groupings}
\label{app:groups}

This appendix gives the numbers behind Section~\ref{sec:groups}.
It first lists the groupings and how their thresholds are set.
It then shows, for E1 and E4, how much the broadcast score of a repeated or more densely sampled content changes under each grouping, and ends with the rankings and the cost.

\paragraph{The groupings.}
Every grouping splits a clip into runs of consecutive frames.
In \emph{groups built by hand}, all copies of each content form one group; we can build these groups only in E1, where we know which frames are copies.
On V-JEPA2, whose E1 clips have 16 contents, this would give 16 groups, and exact values would need $2^{16} = 65{,}536$ model evaluations per clip.
So on V-JEPA2, in each of the reference, target and control clips, all frames that show the target content form one group, as before, but the 15 other contents are joined into pairs, each group holding every frame of its contents.
To form the pairs, we take the other contents in their order in the video and split them into those that come before the target content and those that come after it; within each part, neighbouring contents are paired, so no pair spans the target content.
Since 15 is odd, one of the two parts has an odd number of contents, and one content is left without a partner.
This gives 7 pairs and 1 single content, that is, 8 groups, plus the group of the target content: 9 groups in all, so exact values need $2^9 = 512$ evaluations.
\emph{DINOv2, average-linkage threshold} is our grouping (Section~\ref{sec:finding-groups}), and \emph{DINOv2, Ward-linkage threshold} is the same with Ward linkage.
\emph{DINOv2, 8 groups} and \emph{DINOv2, 4 groups} cut the average-linkage tree into a fixed number of groups, \emph{8 windows} and \emph{4 windows} split the clip into a fixed number of windows, and \emph{windows of 4 frames} have a fixed width; on TRN, which has 8 frames, these numbers are halved.

\paragraph{Thresholds.}
For each model and linkage, $\tau$ is set on videos that the tests do not use, so that the median clip has half as many groups as frames: 8 for 16 frames, and 4 for TRN.
With average linkage, $\tau$ is 0.367 (R3D-50), 0.397 (R3D-18), 0.389 (MC3-18), 0.374 (V-JEPA2) and 0.453 (TRN); with Ward linkage, it is 0.404, 0.424, 0.420, 0.413 and 0.484.
The number of groups is kept between 2 and 8 (up to 12 on MC3-18 in E4), because exact group values evaluate the model on every set of groups: $2^8 = 256$ sets for 8 groups.

\paragraph{Repeated frames (E1).}
For each target, the per-copy ratio $r_\phi$ is the mean broadcast score of one copy of the target in the target clip, divided by the mean broadcast score of one copy in the reference clip.
Table~\ref{tab:groups-e1} gives its median over targets, at the largest number of copies, with exact copies.
Figure~\ref{fig:groups} shows $r_\phi / r_I$; here we show $r_\phi$ itself, because Proposition~\ref{prop:group} is about whether a group keeps its value, that is, whether $r_\phi = 1$ (Section~\ref{sec:group-results}).
Groups built by hand keep $r_\phi$ at 0.94--1.12 on all five models, with dilution slopes $\beta$ of $+0.04$ to $+0.17$, and at 0.94--1.04 in the control clips, which are not in the table.
Our grouping keeps $r_\phi$ at 0.97--1.07 on all five models, while frame-level Shapley values fall to 0.16--0.62 and the windows to 0.26--0.93.
In the control clips, where the target is not repeated, $r_\phi$ is 0.91--1.12 for every grouping, except windows of 4 frames on MC3-18 (0.70) and V-JEPA2 (0.86): on these two models, insertion makes the control clips longer too, so they also get more windows.
So the changes in the target clips come from repeating the target.
On TRN, R3D-18 and R3D-50, two rows repeat each other: these models use reallocation, which keeps the clip at the model's input length (8 or 16 frames), so windows of 4 frames (2 on TRN) split the clip into exactly 4 windows, the same as the row ``4 windows'' on R3D-18 and R3D-50 and the row ``8 windows'', which is 4 windows on TRN.

\begin{table}[pos=h]
\centering
\caption{E1: per-copy ratio $r_\phi$ of the target, at the largest number of copies, with exact copies; medians over targets. Top: target clips, with the dilution slope $\beta$ in brackets. Bottom: control clips. On TRN, the fixed numbers of groups and windows are 4 and 2 instead of 8 and 4. The groups built by hand come from a separate run on clips with the same $r_I$. Frame-level Shapley values and group values use freezing on TRN, R3D-18 and R3D-50, and deletion on MC3-18 and V-JEPA2.}
\label{tab:groups-e1}
\small
\setlength{\tabcolsep}{4pt}
\begin{tabular}{lccccc}
\toprule
grouping & TRN & R3D-18 & R3D-50 & MC3-18 & V-JEPA2 \\
\midrule
\multicolumn{6}{l}{\emph{target clips}: $r_\phi$ ($\beta$)} \\
model's change $r_I$, for comparison & 1.32 & 1.27 & 1.01 & 2.88 & 0.87 \\
frame-level Shapley values        & 0.50 ($-0.94$) & 0.54 ($-0.45$) & 0.62 ($-0.36$) & 0.49 ($-0.30$) & 0.16 ($-0.71$) \\
groups built by hand              & 1.12 ($+0.17$) & 1.06 ($+0.05$) & 1.09 ($+0.06$) & 1.02 ($+0.09$) & 0.94 ($+0.04$) \\
DINOv2, average-linkage threshold & \textbf{1.07} ($+0.12$) & \textbf{1.04} ($+0.05$) & \textbf{1.05} ($+0.04$) & \textbf{1.05} ($+0.03$) & \textbf{0.97} ($-0.01$) \\
DINOv2, Ward-linkage threshold    & 1.13 ($+0.19$) & 1.23 ($+0.13$) & 1.19 ($+0.09$) & 0.96 ($-0.02$) & 0.73 ($-0.14$) \\
DINOv2, 8 groups                  & 1.12 ($+0.17$) & 1.07 ($+0.05$) & 1.09 ($+0.06$) & 0.97 ($0.00$) & -- \\
DINOv2, 4 groups                  & 1.00 ($0.00$) & 0.94 ($-0.03$) & 0.98 ($-0.03$) & 1.02 ($+0.02$) & 0.72 ($-0.10$) \\
8 windows                         & 0.58 ($-0.78$) & 0.58 ($-0.39$) & 0.66 ($-0.29$) & 0.83 ($-0.07$) & -- \\
4 windows                         & 0.74 ($-0.39$) & 0.70 ($-0.20$) & 0.81 ($-0.15$) & 0.93 ($-0.02$) & 0.35 ($-0.31$) \\
windows of 4 frames               & 0.58 ($-0.78$) & 0.70 ($-0.20$) & 0.81 ($-0.15$) & 0.65 ($-0.18$) & 0.26 ($-0.49$) \\
\midrule
\multicolumn{6}{l}{\emph{control clips}: $r_\phi$} \\
frame-level Shapley values        & 0.98 & 1.07 & 0.99 & 0.79 & 0.86 \\
DINOv2, average-linkage threshold & 0.97 & 1.00 & 0.96 & 0.97 & 1.01 \\
DINOv2, Ward-linkage threshold    & 1.00 & 1.12 & 1.00 & 0.91 & 1.02 \\
DINOv2, 8 groups                  & 0.99 & 0.99 & 0.95 & 0.95 & -- \\
DINOv2, 4 groups                  & 0.96 & 0.94 & 0.98 & 0.93 & 1.04 \\
8 windows                         & 0.94 & 1.04 & 0.93 & 0.94 & -- \\
4 windows                         & 1.12 & 1.03 & 1.02 & 0.95 & 1.06 \\
windows of 4 frames               & 0.94 & 1.03 & 1.02 & 0.70 & 0.86 \\
\bottomrule
\end{tabular}
\end{table}

\paragraph{Denser sampling (E4).}
For each video, $r_\phi$ is the mean broadcast score of one frame of the target segment at $d = 3$, divided by the mean broadcast score of one frame of that segment in the base clip.
Table~\ref{tab:groups-fr} gives its median over videos.
It also gives the share of inversions, which in E4 differs from that of E1 (Section~\ref{sec:readouts}): it is computed within one clip, so it exists for the base clip as well as for the denser clip.
We compute it separately in each E4 clip: the base clip, the target clip, in which the target segment is sampled more densely, and the control clip, in which the least important segment is.
In each of these clips, we take every other segment whose group Shapley value in that clip is more than 0.01 below that of the target segment, and count it as an inversion if its frames have a higher mean score than the frames of the target segment (Section~\ref{sec:framerate}); the scores are those of the row: frame-level Shapley values, or the broadcast scores of a grouping.
Table~\ref{tab:groups-fr} gives this share in the base clip and in the target clip at $d = 3$, averaged over videos; a video counts only if it has at least one such segment, and a denser clip only if the model's predicted class does not change.
Our grouping keeps $r_\phi$ at 0.98 on MC3-18 and 1.04 on V-JEPA2, against 0.62 and 0.49 for frame-level Shapley values.
On V-JEPA2, its inversions stay at 0.21 and 0.23, while those of frame-level Shapley values and of every other grouping end at 0.38--0.42; the grouping ``4 windows'' has no inversions in the base clip by construction: it splits the 16 frames into the same four segments of 4 frames that E4 compares, so each frame displays the group Shapley value of its segment, which is the value that decides which segment matters more.
On MC3-18, denser sampling does not raise the inversions of frame-level Shapley values (0.17 and 0.08), so there is no ranking error for grouping to remove.

\begin{table}[pos=h]
\centering
\caption{E4 at $d = 3$: ratio $r_\phi$ for one frame of the target segment, with $\beta$ in brackets (medians over videos), and the share of inversions in the base clip $\to$ in the target clip at $d = 3$ (means over videos). The share of inversions is available for 42 and 26 videos on MC3-18, and 28 and 27 on V-JEPA2.}
\label{tab:groups-fr}
\small
\setlength{\tabcolsep}{4pt}
\begin{tabular}{lcccc}
\toprule
 & \multicolumn{2}{c}{$r_\phi$ ($\beta$)} & \multicolumn{2}{c}{share of inversions} \\
\cmidrule(lr){2-3} \cmidrule(lr){4-5}
grouping & MC3-18 (48 videos) & V-JEPA2 (29 videos) & MC3-18 & V-JEPA2 \\
\midrule
model's change $r_I$, for comparison & 0.90 & 0.94 & -- & -- \\
frame-level Shapley values        & 0.62 ($-0.44$) & 0.49 ($-0.50$) & 0.17 $\to$ 0.08 & 0.26 $\to$ 0.41 \\
DINOv2, average-linkage threshold & \textbf{0.98} ($-0.02$) & \textbf{1.04} ($+0.04$) & 0.13 $\to$ 0.15 & 0.21 $\to$ 0.23 \\
DINOv2, Ward-linkage threshold    & 0.77 ($-0.20$) & 0.63 ($-0.38$) & 0.06 $\to$ 0.04 & 0.19 $\to$ 0.42 \\
DINOv2, 8 groups                  & 0.94 ($-0.06$) & 0.79 ($-0.17$) & 0.03 $\to$ 0.02 & 0.21 $\to$ 0.42 \\
DINOv2, 4 groups                  & 0.98 ($-0.02$) & 0.89 ($-0.12$) & 0.13 $\to$ 0.11 & 0.36 $\to$ 0.40 \\
8 windows                         & 0.90 ($-0.10$) & 0.59 ($-0.43$) & 0.00 $\to$ 0.04 & 0.06 $\to$ 0.40 \\
4 windows                         & 0.90 ($-0.11$) & 0.59 ($-0.56$) & 0.00 $\to$ 0.08 & 0.00 $\to$ 0.42 \\
windows of 4 frames               & 0.61 ($-0.44$) & 0.37 ($-0.85$) & 0.00 $\to$ 0.01 & 0.00 $\to$ 0.38 \\
\bottomrule
\end{tabular}
\end{table}

\paragraph{Rankings (E1).}
Table~\ref{tab:groups-inv} gives the share of inversions (Section~\ref{sec:readouts}) in the E1 target clips at the largest number of copies, as means over targets with 95\% intervals from 2{,}000 resamples of videos.
On TRN, R3D-18 and R3D-50, our grouping has fewer inversions than both frame-level Shapley values and 8 windows, and the intervals do not overlap.
On V-JEPA2, it has fewer, but the intervals overlap, and on MC3-18, inversions are rare for all three.

\begin{table}[pos=h]
\centering
\caption{E1: share of inversions in the target clips at the largest number of copies, means over targets with 95\% intervals. Windows: 8 windows (4 on TRN and V-JEPA2). Bold: the interval does not overlap the other two.}
\label{tab:groups-inv}
\small
\begin{tabular}{lccc}
\toprule
model & frame-level Shapley values & DINOv2, average-linkage threshold & windows \\
\midrule
TRN     & 0.36 $[0.31, 0.42]$ & \textbf{0.01} $[0.00, 0.03]$ & 0.33 $[0.28, 0.39]$ \\
R3D-18  & 0.19 $[0.14, 0.25]$ & \textbf{0.04} $[0.01, 0.08]$ & 0.33 $[0.26, 0.40]$ \\
R3D-50  & 0.13 $[0.07, 0.20]$ & \textbf{0.01} $[0.00, 0.03]$ & 0.25 $[0.17, 0.34]$ \\
V-JEPA2 & 0.19 $[0.13, 0.26]$ & 0.08 $[0.01, 0.18]$ & 0.26 $[0.14, 0.40]$ \\
MC3-18  & 0.02 $[0.01, 0.03]$ & 0.08 $[0.03, 0.13]$ & 0.06 $[0.03, 0.09]$ \\
\bottomrule
\end{tabular}
\end{table}

\paragraph{Cost.}
Table~\ref{tab:groups-cost} gives the median number of model evaluations per clip.
Frame-level Shapley values are sampled from 64 or 32 random orderings, while the group values of our grouping are exact.
On R3D-50, R3D-18 and TRN, the counts include a factor of 2, because freezing averages two ways of filling a gap.

\begin{table}[pos=h]
\centering
\caption{Median number of model evaluations per clip.}
\label{tab:groups-cost}
\small
\begin{tabular}{llccc}
\toprule
test & model & frame-level Shapley values & DINOv2, average-linkage threshold & ratio \\
\midrule
E1 & TRN     & 510   & 14  & 36 \\
E1 & R3D-18  & 1{,}662 & 30  & 55 \\
E1 & R3D-50  & 1{,}662 & 62  & 27 \\
E1 & MC3-18  & 1{,}115 & 255 & 4.4 \\
E1 & V-JEPA2 & 571   & 255 & 2.2 \\
E4 & MC3-18  & 1{,}107 & 511 & 2.2 \\
E4 & V-JEPA2 & 573   & 127 & 4.5 \\
\bottomrule
\end{tabular}
\end{table}

\FloatBarrier

\end{document}